\pdfoutput=1
\documentclass[conference,9pt]{IEEEtran}
\IEEEoverridecommandlockouts
\usepackage[T1]{fontenc}
\usepackage{microtype}
\usepackage{cite}
\usepackage{amsmath,amssymb}
\usepackage{booktabs,array,multirow}
\usepackage{graphicx}
\usepackage[table]{xcolor}
\usepackage{pifont}
\usepackage[caption=false,font=footnotesize,labelformat=simple]{subfig}

\usepackage{capt-of}
\usepackage{float}
\usepackage[scaled=0.96]{helvet}
\usepackage[most]{tcolorbox}
\usepackage{xurl}
\usepackage[hidelinks]{hyperref}
\hypersetup{pdfauthor={},pdftitle={ThermArena}}

\definecolor{promptframe}{HTML}{284C63}
\definecolor{promptback}{HTML}{F6F9FB}
\definecolor{slotcolor}{HTML}{0072B2}
\definecolor{ruleink}{HTML}{A6BAC5}
\newtcolorbox{promptbox}[2][]{enhanced,breakable,
  colback=promptback,colframe=ruleink,boxrule=0.4pt,sharp corners,
  left=5pt,right=5pt,top=3pt,bottom=3pt,boxsep=2pt,
  before skip=7pt,after skip=4pt,
  fonttitle=\sffamily\bfseries\small,coltitle=white,colbacktitle=promptframe,
  title={#2},fontupper=\sffamily\small\raggedright,#1}
\newcommand{\apphead}[1]{\gdef\appcurrent{#1}}
\makeatletter
\def\ps@thermappendix{%
  \def\@oddhead{\vbox{\hbox to \textwidth{\sffamily\footnotesize\color{promptframe}%
    \textbf{ThermArena}\quad\textcolor{ruleink}{\textbar}\quad\appcurrent\hfil\textbf{\thepage}}%
    \vskip 3pt{\color{ruleink}\hrule height 0.4pt}}}%
  \let\@evenhead\@oddhead\let\@oddfoot\@empty\let\@evenfoot\@empty}
\makeatother
\newcommand{\appsheet}[1]{\clearpage\apphead{#1}}

\begin{document}
\bstctlcite{BSTcontrol}

\title{From Design Automation to Research Automation:\\ A Thermal Modeling Case Study in Advanced Packaging}

\author{\IEEEauthorblockN{Zhen Hang\textsuperscript{1,*}, Kuiye Ding\textsuperscript{1,*}, Hongshang Liao\textsuperscript{2}, Jack Wei\textsuperscript{3}, and Wei Xing\textsuperscript{4}}
\IEEEauthorblockA{\textsuperscript{1}University of Technology Sydney, Australia\qquad
\textsuperscript{2}Shenzhen University, China\\
\textsuperscript{3}Shanghai Jiao Tong University, China\qquad
\textsuperscript{4}The University of Sheffield, UK}}

\maketitle
\raggedbottom

\begin{abstract}
Thermal surrogates accelerate chiplet design, but developing them requires researchers to decide which models to build, which experiments to run, and which ideas to abandon. We introduce ThermArena, a framework that delegates these research decisions to AI agents. Given a prediction objective, training data, and a four- to eight-hour active-work budget, agents independently formulate hypotheses, design controlled experiments, and refine their models based on experimental evidence. Across 21 autonomous research runs under seven settings, every submitted model outperforms nine human-designed baselines and a four-model ensemble of the strongest baseline on 3,000 held-out temperature fields. Median RMSE and peak-temperature error decrease by 27.0\% and 53.0\%, respectively, relative to the strongest single-model baseline. Beyond accuracy improvements, the agents converge on effective modeling strategies, such as separating global temperature from spatial variations, and reject seemingly promising designs through controlled comparisons. After retraining, 14 of the 21 model recipes outperform the strongest baselines on both layout and material variation tasks. Although zero-shot generalization to unseen packages remains challenging, changing the validation objective leads agents to favor physics-informed designs. These results suggest that AI agents can assume substantial responsibility for developing EDA models, while researchers retain control over research objectives and evaluation criteria. Code, logs, and model weights are available at \url{https://github.com/Day333/ThermArena}.
\end{abstract}

\section{Introduction}
\label{sec:intro}
Thermal models help engineers decide where to place chiplets. Developing the model itself calls for a different set of decisions. Should a network predict the temperature at each grid point directly, or predict the mean temperature and local deviations separately? In a repeat run of ThermArena, an AI agent posed this question, implemented both designs, and held the other settings fixed. Separating the two predictions reduced validation error by 15.7\%. The researchers specified the objective and budget. The agent formulated the hypothesis and designed the comparison.

This shift from \emph{design automation} to \emph{research automation} raises two questions. How often can agents improve on human-designed models under a fixed objective? What can engineers reuse when the chip design changes?

Coding agents such as Codex~\cite{codex} use large language models to plan experiments, write code, and analyze results~\cite{mlagentbench,agentlab,aiscientist}. In electronic design automation (EDA), agents generate register-transfer-level code~\cite{mage}, repair design-rule violations~\cite{drcagent}, and improve tools and algorithms~\cite{audopeda,abc,cheap}. Machine learning benchmarks typically score the resulting model on held-out data from the same task~\cite{mlagentbench,mle,rebench}. In chip design, engineers also want to deploy the trained model on a new package or reuse its architecture and training procedure (\emph{recipe}) on a related task.

Thermal prediction lets us test both forms of reuse. Designers rely on compact models~\cite{hotspot} and learned surrogates~\cite{deepoheat,thermfm} to screen layouts and cooling options. OpenTherm~\cite{thermalbench} progresses from fixed designs (S1) to variable chiplet layouts (S2), material properties (S3), and ambient temperature and cooling (S4). We choose S4 for development because it covers the widest range of conditions. The objective is to minimize root mean squared error (RMSE) between predicted and simulated temperature fields on the S4 validation set.

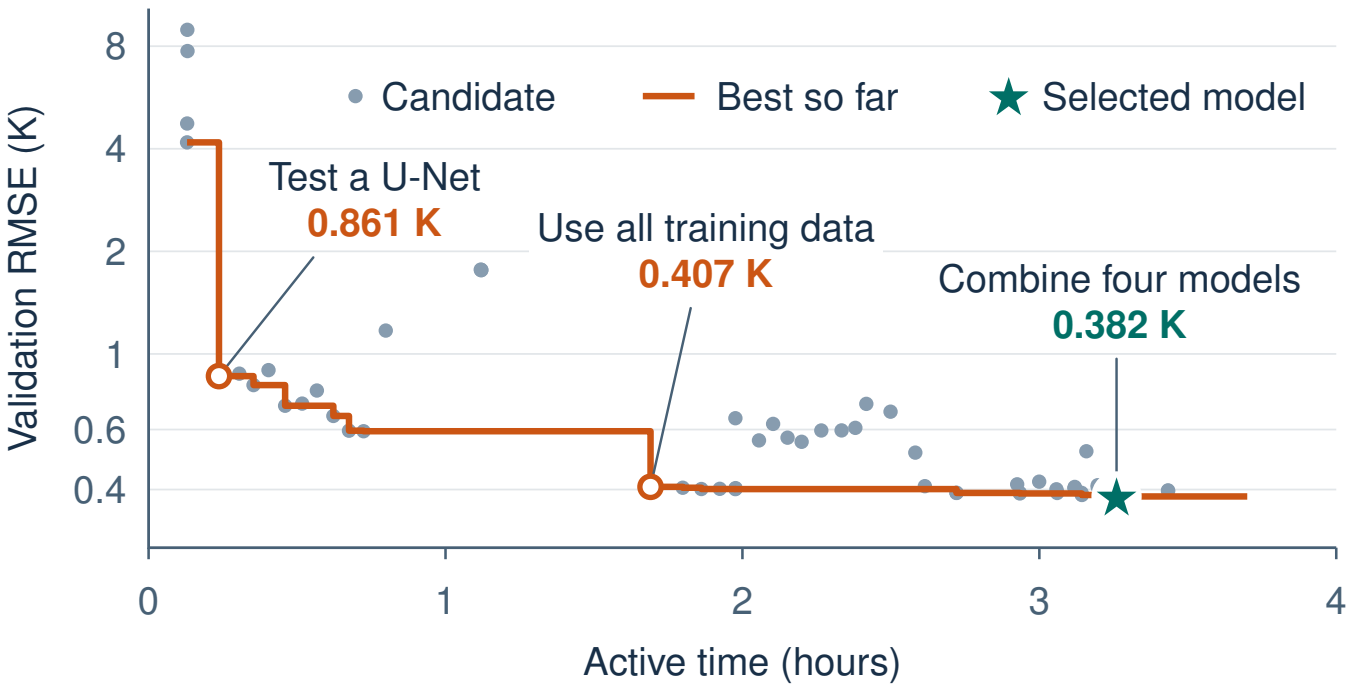
\begin{figure}[!t]
\centering
\definecolor{runInk}{HTML}{182F47}
\definecolor{runSlate}{HTML}{476075}
\definecolor{runDot}{HTML}{879CAF}
\definecolor{runBest}{HTML}{CB5514}
\definecolor{runFinal}{HTML}{006F66}
\resizebox{\columnwidth}{!}{%
\begin{tikzpicture}[x=.36pt,y=.433pt,font=\sffamily\fontsize{7.5}{8.6}\selectfont,
  text=runInk,inner sep=0pt,
  event/.style={align=center,fill=white,inner xsep=1.4pt,inner ysep=.4pt,font=\sffamily\fontsize{7.5}{8.6}\selectfont},
  pointer/.style={draw=runSlate,line width=.46pt,line cap=round}]
\foreach \y/\v in {130.2458/0.4,156.2896/0.6,189.1008/1,233.6229/2,278.145/4,322.6671/8}{
  \draw[runSlate!16,line width=.33pt] (432,\y)--(1052,\y);
  \node[anchor=east,text=runSlate] at (421,\y) {\v};}
\draw[runSlate,line width=.52pt] (432,339)--(432,105)--(1052,105);
\foreach \i in {0,...,4}{
  \draw[runSlate,line width=.48pt] (432+155*\i,105)--++(0,-5);
  \node[text=runSlate] at (432+155*\i,82) {\i};}
\node[rotate=90] at (368,222) {Validation RMSE (K)};
\node at (742,54) {Active time (hours)};
\foreach \x/\y [count=\i] in {
452.0847/280.9231,452.1272/289.1108,452.2154/329.7778,452.3041/320.5555,468.7406/179.4691,
479.3671/180.5402,486.7637/175.5741,494.5892/182.0728,503.2673/166.6114,512.1623/167.5415,
519.8432/173.2169,528.4478/162.1836,536.6110/155.7799,544.2203/155.5491,555.8073/199.2419,
605.4090/225.6991,605.5738/225.4313,605.7387/225.5372,694.0287/131.4136,710.8315/131.0258,
720.5695/130.4696,730.1752/130.5541,738.3076/130.4346,738.3231/161.1990,738.3749/130.5709,
738.4073/130.8537,750.6419/151.5689,758.0163/158.7347,765.5501/152.7552,772.9041/150.9630,
783.1756/155.8794,793.7650/155.9070,800.9434/157.0171,806.6702/167.4244,819.3166/164.0343,
832.2467/146.2684,837.2320/131.7085,853.7373/128.7663,853.7970/128.8237,885.4238/132.5042,
886.7960/128.8240,886.8314/128.5473,896.9161/133.6609,905.9224/130.3489,906.2450/129.1374,
906.2974/128.7496,915.4752/130.6798,915.4752/130.9124,915.4752/131.0828,915.4752/131.3744,
919.0415/128.8074,919.1321/128.0690,919.2289/127.8824,921.5456/146.8581,927.4570/131.3623,
927.4570/132.1113,930.6167/127.7145,930.6637/127.9729,934.0295/129.3988,934.0295/129.8980,
934.0295/129.9027,937.3040/127.2446,937.3566/127.3581,937.4083/127.8595,937.4454/127.3620,
964.1911/129.6224,964.1911/129.8797}{
  \coordinate (c\i) at (\x,\y);
  \fill[runDot] (c\i) circle[radius=1.35pt];}
\draw[runBest,line width=1.22pt,line join=round]
  (c1) -| (c5) -| (c7) -| (c9) -| (c12) -| (c13) -| (c14)
  -| (c19) -| (c20) -| (c21) -| (c23) -| (c38) -| (c42)
  -| (c52) -| (c53) -| (c57) -| (c62) -- (1005.539,127.2446);
\fill[runDot] (540,301) circle[radius=1.35pt];
\node[anchor=west] at (553,301) {Candidate};
\draw[runBest,line width=1.22pt] (690,301)--(717,301);
\node[anchor=west] at (728,301) {Best so far};
\node[text=runFinal] at (881,301) {\large\ding{72}};
\node[anchor=west] at (898,301) {Selected model};
\draw[pointer] (c5)--(518,231);
\draw[pointer] (c19)--(715,209);
\draw[pointer] (c62)--(937.304,187);
\foreach \i in {5,19}{\draw[runBest,fill=white,line width=1pt] (c\i) circle[radius=2pt];}
\node[text=runFinal,fill=white,circle,inner sep=-.5pt] at (c62) {\large\ding{72}};
\node[event] at (550,256) {Test a U-Net\\\textcolor{runBest}{\bfseries 0.861 K}};
\node[event] at (723,234) {Use all training data\\\textcolor{runBest}{\bfseries 0.407 K}};
\node[event] at (939,212) {Combine four models\\\textcolor{runFinal}{\bfseries 0.382 K}};
\end{tikzpicture}}
\caption{The second single-agent search with web access and FSU-FNO code (\mbox{Solo+Code-2}). The curve shows the best validation RMSE so far (log scale). The clock pauses during unattended training. The selected ensemble achieved 0.387~K on the held-out test, the lowest RMSE across 21 main searches.}
\label{fig:teaser}
\end{figure}

We run three searches in each of seven settings. One agent (\emph{Solo}) or a team with four roles (\emph{Team}) chooses the experiments and the final model (Fig.~\ref{fig:teaser}). We vary the time budget, web access, and access to the code of FSU-FNO, our strongest S4 baseline.

An independent evaluator tests each frozen model on new S4 fields and five unseen packages (S5), then retrains its recipe on S1--S3. The best S4 recipe also ranks first on S2 and S3.

The search logs reveal which ideas agents kept and why. In 16 of the 21 main submissions, every network separated the mean temperature from the spatial pattern. One team asked whether it could exploit layout symmetries. Against the same control, averaging predictions over reflected views reduced validation RMSE by 1.3\%, while averaging over rotations increased it by 20.4\% (Fig.~\ref{fig:framework}). In a separate run with researcher input, a team reversed its initial preference for specialized models when a larger experiment favored a single shared model.

Researchers can steer this process through the examples they choose for validation. In six additional searches, agents trained on S4 and used the five new packages to guide experiments. They built thermal resistance and heat spreading into their models. All six beat every main submission on the packages used for feedback. On the hidden S4 test, every main submission beat all six.

We make three contributions.
\par\smallskip
\noindent\textbf{A protocol for research automation.}
ThermArena records the hypotheses, comparisons, and decisions behind each submission. A separate evaluator tests the selected model and retrains its recipe. We report all 32 runs, including 21 main searches, two repeats, six searches with new-package feedback, and three interventions.

\par\smallskip
\noindent\textbf{Consistent gains over human-designed models.}
All 21 main submissions outperform FSU-FNO and its four-model ensemble on the S4 test. The 12 offline searches had no access to FSU-FNO code and achieved a median RMSE of 0.445~K. When we omit any one of the seven settings, the median across the remaining 18 searches stays at least 25\% below FSU-FNO.

\par\smallskip
\noindent\textbf{Reuse across tasks and packages.}
After retraining, 16 recipes beat FSU-FNO on the layout task and 15 on the material task. On five new packages, both the error metric and the choice of validation packages change which model ranks first.
\par\smallskip

\section{Related Work}
\label{sec:background}

\subsection{Learning to Predict Temperature Fields}
\label{sec:bg_thermal}
Thermal models must capture both heat spreading across a package and sharp temperature changes near chiplet edges. Neural operators learn mappings between fields~\cite{deeponet,fno}. The Fourier neural operator (FNO) mixes features in the frequency domain. U-FNO adds a U-Net to refine local features~\cite{ufno,unet}. For 3D integrated circuits, DeepOHeat learns a heat conduction operator~\cite{deepoheat}, and SAU-FNO uses self-attention~\cite{saufno}.

Foundation models such as Poseidon learn from multiple families of partial differential equations (PDEs)~\cite{poseidon}. Huang et al.\ adapt a pretrained PDE model to 3D chip thermal simulation with limited data~\cite{thermfm}. OpenTherm~\cite{thermalbench} provides eight reference models, including three sizes of Therm-FM, and separate tests on familiar and unseen packages.

\subsection{Agents for Design and Research}
\label{sec:bg_agents}
VFlow searches for agent workflows that generate Verilog~\cite{vflow}. Kim et al.\ use a supplied electrothermal model to optimize transistor geometry~\cite{cfet}. Wei et al.\ survey how AI can help design the hardware it runs on~\cite{selfscaling}. Agents can also develop the design tools themselves~\cite{audopeda,abc}. Zhu et al.\ report eight trials of algorithm discovery across EDA problems~\cite{cheap}. Here we repeat the same model development task under seven settings to measure how consistently agents improve on existing designs.

Research benchmarks evaluate model development~\cite{mlagentbench,mle,rebench} and compare search strategies~\cite{airadojo,aira2,fml}. Documented experimental pitfalls~\cite{luo2025} motivate recording the evidence behind each decision. In scientific computing, agents build PDE surrogates~\cite{pinnsagent}, collaborate on model discovery~\cite{agenticsciml}, and design neural operators~\cite{aisc,song2026}. Chan and Mora Jimenez~\cite{priorfeedback} show that reassigning validation scores changes an agent's next fine-tuning choice. Physical tests can expose errors that validation scores miss~\cite{physaudit}. We connect these research decisions to two forms of reuse in chip design. We test frozen models on new packages and retrain the same recipes on related tasks.

\section{ThermArena Research Protocol}
\label{sec:method}

\begin{figure*}[t]
\centering
\definecolor{taInk}{HTML}{172F48}
\definecolor{taBlue}{HTML}{185E95}
\definecolor{taTeal}{HTML}{00776C}
\definecolor{taRust}{HTML}{B34912}
\definecolor{taLine}{HTML}{ACBECC}
\newcommand{\taPower}[1]{\includegraphics[viewport=14.5 1.54 102.86 89.9,clip,width=#1]{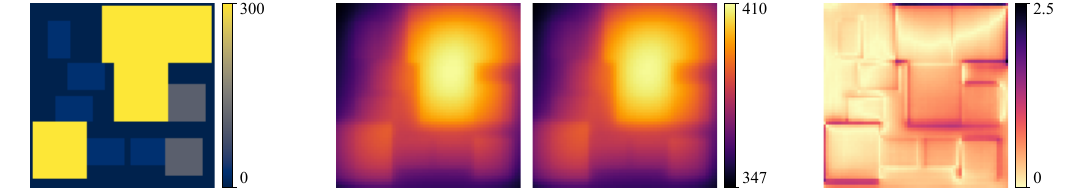}}
\resizebox{\textwidth}{!}{%
\begin{tikzpicture}[x=1pt,y=1pt,line cap=round,line join=round,>=stealth,
 every node/.style={font=\sffamily\fontsize{8.6}{10.2}\selectfont,text=taInk,inner sep=0pt,outer sep=0pt,align=center},
 hd/.style={font=\sffamily\bfseries\fontsize{10.4}{12}\selectfont},
 sub/.style={font=\sffamily\fontsize{8}{9.4}\selectfont},
 arr/.style={->,line width=.95pt,draw=taBlue}]
\path[use as bounding box] (0,0) rectangle (516,141);
\node[hd] at (60,133) {Researchers set the goal};
\node[hd,text=taBlue] at (237,133) {Agents test ideas};
\node[hd] at (435,133) {Independent tests};
\draw[arr,taLine] (129,133)--(180,133);
\draw[arr,taLine] (294,133)--(372,133);
\node at (60,111) {Predict chip temperatures};
\node at (25,78) {\taPower{46pt}};
\node at (95,78) {\includegraphics[viewport=161.38 1.54 249.74 89.9,clip,width=46pt]{figures/prediction_s4.pdf}};
\draw[arr] (51,78)--(69,78);
\node[sub] at (25,45) {Power};
\node[sub] at (95,45) {Temperature};
\node at (60,18) {Minimize prediction error\\within a time budget};
\draw[taLine!65,line width=.5pt] (130,3)--(130,117) (345,3)--(345,117);
\foreach \x in {162,237,312}{\fill[taBlue!7] (\x,102) circle(15pt);}
\begin{scope}[shift={(162,102)},draw=taBlue,line width=1pt]
\draw (-3,-4) .. controls (-3,-1) and (-6,-1) .. (-6,3) arc(180:0:6) .. controls (6,-1) and (3,-1) .. (3,-4)--cycle;
\draw (-2.6,-6.4)--(2.6,-6.4) (-1.4,-8.6)--(1.4,-8.6) (0,-4)--(0,.3) (-2,2)--(0,.1)--(2,2);
\end{scope}
\begin{scope}[shift={(237,102)},draw=taBlue,line width=1.2pt]
\draw (-5,4)--(-9,0)--(-5,-4) (5,4)--(9,0)--(5,-4) (2,7)--(-2,-7);
\end{scope}
\begin{scope}[shift={(312,102)},draw=taBlue,line width=1pt]
\draw (-9,-7)--(9,-7);
\foreach \x/\h in {-6/5,0/-1,6/8}{\fill[taBlue] (\x-1.8,-5) rectangle (\x+1.8,\h);}
\end{scope}
\draw[arr] (181,102)--(218,102);
\draw[arr] (256,102)--(293,102);
\node at (162,79) {\textbf{Propose}};
\node at (237,79) {\textbf{Build and train}};
\node at (312,79) {\textbf{Compare}};
\draw[arr,rounded corners=7pt] (312,70)--(312,60)--(162,60)--(162,70);
\node[fill=white,text=taBlue,inner xsep=5pt] at (237,60) {Revise the model};
\node at (237,39) {How does averaging across views affect error?};
\node at (155,16) {\reflectbox{\taPower{22pt}}};
\node[anchor=west,align=left] at (172,16) {Reflected views\\[1pt]\textcolor{taTeal}{\textbf{1.3\% lower}}};
\node at (259,16) {\rotatebox{90}{\taPower{22pt}}};
\node[anchor=west,align=left] at (276,16) {Rotated views\\[1pt]\textcolor{taRust}{\textbf{20.4\% higher}}};
\node at (435,111) {Runs that beat the best baseline};
\foreach \y/\n/\taText in {84/21/{New samples from familiar packages},52/14/Both related tasks after retraining,20/0/{New packages, no retraining}}{
 \node[anchor=west] at (357,\y+7) {\taText};
 \foreach \i in {1,...,21}{
 \ifnum\i>\n \draw[taLine,line width=.7pt] (353+6.1*\i,\y-6) circle(2.1pt);
 \else \fill[taTeal] (353+6.1*\i,\y-6) circle(2.35pt);\fi}
 \node[anchor=east,hd] at (515,\y-6) {\n/21};}
\end{tikzpicture}}
\caption{ThermArena. Team-1 tested reflections and rotations against the same control (center, Table~\ref{tab:design}). Filled dots count submissions with lower test RMSE than the best human-designed baseline. The middle row requires wins on both the layout (S2) and material (S3) tasks.}
\label{fig:framework}
\end{figure*}

Researchers fix the objective, data access, and budget before each search. Agents decide what to test, when to change direction, and which model to submit with its training recipe (Fig.~\ref{fig:framework}).

\subsection{Task and Research Settings}
\label{sec:contract}
In the 21 main searches, agents rank candidates by RMSE on 1,200 S4 validation fields. Each search starts with OpenTherm code and reference implementations. One agent handles all steps in Solo. Team divides the work among four roles (Planner, Researcher, Engineer, and Reviewer).

Table~\ref{tab:settings} lists the settings. Solo+Code adds FSU-FNO source code to Solo+Web. Team-6h and Team-8h extend the offline Team budget. A trailing number identifies a run, so Solo+Code-2 is the second of three searches. R marks a new search with fresh seeds in a clean workspace.

\begin{table}[t]
\centering
\caption{Research settings. Hours give the active time budget for the entire search. All searches start with OpenTherm code.}
\label{tab:settings}
\footnotesize
\setlength{\tabcolsep}{2.4pt}
\renewcommand{\arraystretch}{1.12}
\begin{tabular*}{\linewidth}{@{\extracolsep{\fill}}lclcc@{}}
\toprule
Setting & Setup & Extra resources & Hours & Runs\\
\midrule
\multicolumn{5}{@{}l}{\textit{Select by S4 validation RMSE (21 main runs)}}\\[1pt]
Solo      & 1 agent & None & 4 & 3\\
Solo+Web  & 1 agent & Web & 4 & 3\\
Solo+Code & 1 agent & Web and FSU-FNO code & 4 & 3\\
\addlinespace[2pt]
Team      & 4 roles & None & 4 & 3\\
Team+Web  & 4 roles & Web & 4 & 3\\
Team-6h   & 4 roles & None & 6 & 3\\
Team-8h   & 4 roles & None & 8 & 3\\
\midrule
\multicolumn{5}{@{}l}{\textit{Select by S5 RMSE (3 initial runs and 3 repeats)}}\\[1pt]
Solo+S5   & 1 agent & Web & 4 & 6\\
\bottomrule
\end{tabular*}
\par\smallskip
\begin{minipage}{\linewidth}\raggedright\footnotesize
The remaining five runs comprise two repeats after large transfer errors and three interventions (Section~\ref{sec:interventions}). Team+Human adds researcher checkpoints, Team+Skill allows instruction changes, and Weight edit modifies trained weights.
\end{minipage}
\end{table}

\subsection{How Agents Run Experiments}
\label{sec:sealed}
The prompt (Appendix~\ref{app:prompts}) asks agents to propose three hypotheses, start with inexpensive trials, and reconsider their approach after three trials without progress. Agents design the comparisons and can change input features, architecture, loss, augmentation, training, and inference. They log each result and decision, then rank finalists on the full validation set.

In main searches, the development environment masks all S1--S4 test labels and all S5 labels. Local files omit S4 and S5 reference scores. The prompt prohibits retrieving hidden labels elsewhere. The same restrictions apply to compute jobs. Each run can execute one GPU job at a time.

\emph{Time budget.} Each agent $a$ logs its active intervals $[s_{a,j},e_{a,j})$ in an append-only file. Planning, coding, analysis, and reporting count toward the budget. We count overlapping intervals once by taking the duration of their union,
\begin{equation}
T_{\mathrm{active}} = \Bigl|\,\bigcup_{a}\bigcup_{j}\,[s_{a,j},\,e_{a,j})\Bigr|.
\label{eq:active}
\end{equation}
Analysis during training counts. The clock pauses during unattended training and queueing. The four-hour prompt reserves the last 30 active minutes for selection and submission. Table~\ref{tab:app_rmse} reports actual time used.

\subsection{Independent Evaluation}
\label{sec:frozen}
Agents freeze one model's code, configuration, preprocessing, and weights. A separate evaluator checks the files against their SHA-256 hashes and computes six metrics (Section~\ref{sec:setup}).

\emph{Can engineers deploy the model directly?} We keep weights, preprocessing, and calibration fixed. OpenTherm generates the S2--S5 fields with HotSpot~\cite{hotspot,thermalbench}. The S4 test draws 300 new fields from each of ten training package families. S5 has 1,000 fields from each of five new packages. In Case14, one chiplet draws 90.9\% of package power, above the training maximum of 69.2\%~\cite{thermalbench}.

\emph{Can engineers reuse the recipe?} The evaluator retrains each design from scratch on S1-steady, S1-transient, S2, and S3 using the submitted schedule and task-specific input and output adapters. For example, Solo+Code-2 replaces its ambient temperature offset with the training set mean on S2 and S3 (Appendix~\ref{app:architectures}).

\subsection{Changing the Validation Objective}
\label{sec:signals}
For six additional searches (Solo+S5), we keep the single agent, web access, code, and four-hour budget of Solo+Web. All 5,000 labeled S5 fields now guide experiments and model selection. The agent uses S4 validation for diagnostics and fits weights, preprocessing, normalization, and calibration on S4 training data alone. S5 scores measure development accuracy for these six runs. The S4 test stays hidden throughout.

\section{Experiments}
\label{sec:exp}

\begin{table*}[t]
\centering
\caption{Test RMSE in kelvin (lower is better). Each setting shows the median and range of three searches. Bold marks the best baseline or setting median in each column. The final row counts wins over the best baseline per task. Agent recipes are retrained from scratch on S1--S3. $^\dagger$ marks large errors (Section~\ref{sec:setup}).}
\label{tab:main}
\footnotesize
\setlength{\tabcolsep}{2.1pt}
\renewcommand{\arraystretch}{1.045}
\begin{tabular*}{\linewidth}{@{\extracolsep{\fill}\hspace{\tabcolsep}}l cccccc@{\hspace{\tabcolsep}}}
\toprule
& \multicolumn{2}{c}{Frozen S4 weights} & \multicolumn{4}{c}{Training on each target task}\\
\cmidrule(lr){2-3}\cmidrule(lr){4-7}
Model or setting & S4 held out & S5 new packages & S1-steady & S1-transient & S2 & S3 \\
\midrule
\multicolumn{7}{l}{\textit{Human-designed models}}\\
FNO & 1.2912 & 42.18 & 0.0252 & 0.0932 & 0.8284 & 0.9619 \\
U-Net & 1.2713 & 18.85 & 0.0773 & 0.0354 & 0.7375 & 0.8432 \\
DeepOHeat & 4.7394 & 23.97 & 0.0574 & 0.8880 & 3.7055 & 3.9699 \\
U-FNO & 0.9391 & 28.15 & 0.0181 & 0.0246 & 0.4442 & 0.6700 \\
SAU-FNO & 0.9532 & 26.12 & 0.0343 & 0.0278 & 0.5336 & 0.7078 \\
Therm-FM-T & 1.0496 & \textbf{8.67} & 0.0321 & 0.0176 & 0.5752 & 0.9105 \\
Therm-FM-B & 0.8462 & 13.06 & 0.0192 & 0.0110 & 0.4610 & 0.7215 \\
Therm-FM-L & 0.8113 & 15.34 & 0.0109 & 0.0087 & 0.3536 & 0.7366 \\
FSU-FNO & 0.5951 & 23.38 & \textbf{0.0067} & 0.0054 & 0.2728 & 0.4642 \\
\addlinespace[2pt]
\midrule
\multicolumn{7}{l}{\textit{Agent-developed models, three searches per setting}}\\
Solo & 0.5120\,{\scriptsize\color{black!77}(0.478--0.515)} & 25.31\,{\scriptsize\color{black!77}(24.8--36.1)} & 0.0365\,{\scriptsize\color{black!77}(0.0332--0.0565)} & 0.0058\,{\scriptsize\color{black!77}(0.0056--113.2$^\dagger$)} & 0.2846\,{\scriptsize\color{black!77}(0.257--0.502)} & 0.4613\,{\scriptsize\color{black!77}(0.460--0.638)} \\
Solo+Web & \textbf{0.4132}\,{\scriptsize\color{black!77}(0.397--0.433)} & 19.96\,{\scriptsize\color{black!77}(9.45--$1.7{\times}10^{6}\!{}^\dagger$)} & 0.0236\,{\scriptsize\color{black!77}(0.0099--0.0347)} & 0.0066\,{\scriptsize\color{black!77}(0.0034--0.0129)} & 0.2509\,{\scriptsize\color{black!77}(0.192--0.257)} & 0.4017\,{\scriptsize\color{black!77}(0.389--0.431)} \\
Solo+Code & 0.4305\,{\scriptsize\color{black!77}(0.387--0.467)} & 26.22\,{\scriptsize\color{black!77}(14.3--43.4)} & 0.0153\,{\scriptsize\color{black!77}(0.0108--0.1235)} & 0.0081\,{\scriptsize\color{black!77}(0.0037--0.1739$^\dagger$)} & \textbf{0.2256}\,{\scriptsize\color{black!77}(0.189--0.256)} & \textbf{0.4006}\,{\scriptsize\color{black!77}(0.372--0.483)} \\
Team & 0.4534\,{\scriptsize\color{black!77}(0.453--0.468)} & 22.18\,{\scriptsize\color{black!77}(21.7--27.1)} & 0.0151\,{\scriptsize\color{black!77}(0.0087--0.0380)} & \textbf{0.0037}\,{\scriptsize\color{black!77}(0.0031--0.0110)} & 0.2360\,{\scriptsize\color{black!77}(0.210--0.237)} & 0.4403\,{\scriptsize\color{black!77}(0.407--0.477)} \\
Team+Web & 0.4819\,{\scriptsize\color{black!77}(0.434--0.511)} & 26.30\,{\scriptsize\color{black!77}(19.6--33.6)} & 0.0347\,{\scriptsize\color{black!77}(0.0288--0.0358)} & 0.0043\,{\scriptsize\color{black!77}(0.0040--0.0076)} & 0.2756\,{\scriptsize\color{black!77}(0.248--0.295)} & 0.4678\,{\scriptsize\color{black!77}(0.419--0.511)} \\
Team-6h & 0.4142\,{\scriptsize\color{black!77}(0.411--0.419)} & 19.55\,{\scriptsize\color{black!77}(18.7--21.6)} & 0.0197\,{\scriptsize\color{black!77}(0.0174--0.0202)} & 0.0083\,{\scriptsize\color{black!77}(0.0023--0.0089)} & 0.2257\,{\scriptsize\color{black!77}(0.202--0.228)} & 0.4097\,{\scriptsize\color{black!77}(0.398--0.412)} \\
Team-8h & 0.4251\,{\scriptsize\color{black!77}(0.403--0.437)} & 23.15\,{\scriptsize\color{black!77}(9.78--31.8)} & 0.0189\,{\scriptsize\color{black!77}(0.0135--0.0382)} & 0.0233\,{\scriptsize\color{black!77}(0.0038--55.96$^\dagger$)} & 0.2367\,{\scriptsize\color{black!77}(0.219--0.396)} & 0.4109\,{\scriptsize\color{black!77}(0.384--0.471)} \\
\addlinespace[2pt]
\midrule
\rowcolor{promptframe!9}
\textbf{All 21 runs} & 0.4342\,{\scriptsize\color{black!77}(0.387--0.515)} & 23.15\,{\scriptsize\color{black!77}(9.45--$1.7{\times}10^{6}\!{}^\dagger$)} & 0.0236\,{\scriptsize\color{black!77}(0.0087--0.1235)} & 0.0066\,{\scriptsize\color{black!77}(0.0023--113.2$^\dagger$)} & 0.2370\,{\scriptsize\color{black!77}(0.189--0.502)} & 0.4193\,{\scriptsize\color{black!77}(0.372--0.638)} \\
\rowcolor{promptframe!9}
\textbf{Wins vs. best} & 21/21 & 0/21 & 0/21 & 8/21 & 16/21 & 15/21 \\
\bottomrule
\end{tabular*}
\end{table*}

\subsection{Experimental Setup}
\label{sec:setup}

\emph{Prediction tasks.} S4 predicts a steady-state temperature field on a $64\times64$ grid. Seven input maps encode chiplet power, two spatial coordinates, thermal conductivity, ambient temperature, heat-transfer coefficient, and convection resistance. Each occupied cell carries its chiplet's nominal power in watts. S4 has 10,800 training, 1,200 validation, and 3,000 test fields.

S5 tests the same model on five unseen packages. Cases 11--15 differ in several properties. Their most distinctive features are chiplet count, power density, size mix, power concentration, and utilization, respectively~\cite{thermalbench}. S2 varies layout and S3 also varies filler conductivity. We use two fixed designs from S1, the industrial package IND-8C for steady prediction and Alpha EV6 (HS-SC) for transient prediction.

\emph{Metrics.} Following OpenTherm~\cite{thermalbench}, we undo normalization and compute errors in kelvin per field, averaging over layers for S1 and then over samples. We report RMSE, mean absolute error (MAE), and maximum absolute error (MaxAE). Peak error is $|\max_p\hat T_p-\max_p T_p|$ for predicted and simulated temperatures at pixels $p$. Top-50 MAE uses the 50 hottest simulated pixels. We pool pixels and samples to compute $R^2$ per output channel, then average across channels. We flag RMSE above ten times the median of all 32 runs on that task.

\emph{Human-designed baselines.} OpenTherm supplies FNO, U-Net, DeepOHeat, U-FNO, SAU-FNO, and three sizes of Therm-FM (T, B, L). Our ninth baseline, FSU-FNO, is a hand-tuned U-FNO variant. It combines Fourier processing along each axis with local U-Net refinement and adds a spectral L1 term to the mean squared error (MSE) loss (Appendix~\ref{app:fsufno}). It has 2.32 million parameters and the lowest baseline RMSE on S1--S4 (Table~\ref{tab:main}).

\emph{Agents and compute.} We use gpt-6.1-sol in Codex for search and gpt-6-astra for weight editing. Final training takes 0.38--3.82 GPU hours across main runs (median 0.99), versus 4.94 for FSU-FNO. These figures exclude candidate trials and span different GPUs (Appendix~\ref{app:names}).

\subsection{Accuracy on the Target Task}
\label{sec:main}

\begin{table}[t]
\centering
\caption{S4 errors in kelvin. Row one averages scores over four seeds. The next three average predictions. Passes count network evaluations per field. Bold marks the lowest reported error.}
\label{tab:app_matched}
\footnotesize
\renewcommand{\arraystretch}{1.11}
\setlength{\tabcolsep}{2.6pt}
\begin{tabular*}{\linewidth}{@{\extracolsep{\fill}}l r c c c c@{}}
\toprule
Model & Passes & \shortstack{Val.\\RMSE}
& \shortstack{Test\\RMSE}
& \shortstack{Peak\\error}
& \shortstack{Top-50\\MAE} \\
\midrule
FSU-FNO, mean over seeds
& 1 & 0.606 & 0.613 & 0.377 & 0.391 \\
FSU-FNO, four models
& 4 & 0.528 & 0.533 & 0.283 & 0.299 \\
\quad + four reflection views
& 16 & 0.534 & 0.539 & 0.282 & 0.299 \\
\quad + eight symmetry views
& 32 & 0.684 & 0.688 & 0.428 & 0.441 \\
\midrule
Median of 21 main runs
& -- & -- & 0.434 & 0.167 & 0.190 \\
Solo+Code-2 (best S4 run)
& 32 & \textbf{0.382} & \textbf{0.387} & \textbf{0.131} & \textbf{0.153} \\
\bottomrule
\end{tabular*}
\end{table}

\emph{How often does a search succeed?} All 21 main submissions beat all nine baselines on the S4 test (Table~\ref{tab:main}). Median RMSE is 0.434~K, 27.0\% below FSU-FNO's 0.595~K. Leaving out one setting at a time gives medians of 0.432--0.445~K over the other 18 searches. The 12 offline searches without FSU-FNO code reach a median of 0.445~K.

All 21 submissions improve at least five of six metrics over FSU-FNO, and 18 improve all six (Table~\ref{tab:app_s4}). Median peak error falls from 0.355 to 0.167~K, Top-50 MAE from 0.370 to 0.190~K, and MAE from 0.460 to 0.299~K. Three submissions have higher MaxAE.

\emph{Can averaging close the gap?} Four additional FSU-FNO models (seeds 0--3) yield a mean test RMSE of 0.613~K with a standard deviation of 0.007~K. Averaging their predictions gives 0.533~K (Table~\ref{tab:app_matched}). Even the worst main submission scores lower (0.515~K). All 21 also beat this ensemble on peak error and Top-50 MAE.

Ten models have fewer parameters than the four-model ensemble (9.28 million) and reach a median RMSE of 0.445~K. FSU-FNO trains without rotations. Averaging eight views per network raises its test RMSE to 0.688~K. We apply four rotations with and without reflection to the non-coordinate inputs, swap coordinate channels when axes switch, and restore each prediction to its original orientation before averaging.

\emph{What did the best search produce?} Solo+Code-2 reaches 0.387~K with four residual U-Nets and eight views per network (32 passes, 27 million parameters). Each predicts a mean temperature rise and a zero-mean spatial pattern, rescales their sum, and adds the ambient temperature. Feature-wise linear modulation (FiLM)~\cite{film} conditions the networks on geometry, power, materials, and cooling.

\begin{figure*}[t]
\centering
\includegraphics[width=0.94\textwidth]{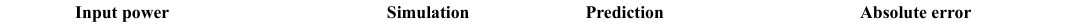}\par
\includegraphics[width=0.94\textwidth]{figures/prediction_s4.pdf}
\caption{One S4 test field from Solo+Code-2. The power map (W) shows chiplet locations. The simulation and prediction share a temperature scale (K). The absolute error map (K) highlights residuals near chiplet edges.}
\label{fig:prediction}
\end{figure*}

The variants differ in Fourier processing, estimated power density, and geometry features. Each trains with MSE, refines with per-field RMSE, and selects a checkpoint on S4 validation data (Appendices~\ref{app:bestmodel} and~\ref{app:architectures}). Figure~\ref{fig:prediction} and Appendix~\ref{app:temperature_fields} show the resulting predictions.

\subsection{How Agents Tested Modeling Decisions}
\label{sec:design}

\emph{Predicting the mean separately.} Ambient temperature shifts the entire field, while layout shapes local hot spots. Solo-3R tested the idea in our opening example. With other settings fixed, predicting the mean and local deviations separately cut validation RMSE from 0.7331 to 0.6177~K (15.7\%, Table~\ref{tab:design}).

Let $e_p=\hat T_p-T_p$ be the error at pixel $p$ and $\bar e$ its average over the $P$ pixels. The mean squared error separates into two terms,
\begin{equation}
\frac{1}{P}\sum_{p=1}^{P}e_p^2
=
\bar e^{\,2}
+
\frac{1}{P}\sum_{p=1}^{P}(e_p-\bar e)^2.
\label{eq:split}
\end{equation}
The first term measures error in the field mean and the second in the spatial pattern. In 16 of 21 main submissions, every network used this split. One more used it in a single member. A Team+Skill pilot used a mean branch without layout information. Its RMSE was 55.7\% higher than that of the unsplit control.

\emph{Testing reflections and rotations.} Team-1 dropped a lookup model when just 2.5\% of validation inputs matched training geometries. The Reviewer suggested testing reflections first (Appendix~\ref{app:quotes}, Box~A1). Reflections preserve the package dimensions along each axis. Quarter turns swap them. In Team+Skill, only 40\% of validation packages had their transposed dimensions represented in training.

In Team-1, reflection averaging cut validation RMSE by 1.3\%, while rotation averaging raised it by 20.4\%. Training with reflections cut RMSE by 13.0\% in Team-3. Solo+Code-2 trained with both transformations, swapped coordinate channels when axes changed, and used all eight views at inference. Combining its four models cut RMSE by 3.3\%.

\emph{Revisiting a pilot result.} In Team+Human, a researcher approved a trial of specialized models. A pilot favored them. In a larger comparison with one view per model, the shared model achieved 0.5785~K validation RMSE versus 0.5930~K for the specialized design. The team revised its conclusion.

\begin{table}[t]
\centering
\caption{Paired comparisons on S4 validation data within each search. Bold marks the lower RMSE (K). Negative $\Delta$ indicates improvement over the control. Pilots are preliminary trials.}
\label{tab:design}
\footnotesize
\setlength{\tabcolsep}{3pt}
\begin{tabular*}{\linewidth}{@{\extracolsep{\fill}}l l c c r@{}}
\toprule
Tested change & Run & Control & Variant & $\Delta$ (\%)\\
\midrule
\multicolumn{5}{@{}l}{\textit{Output decomposition}}\\
Separate mean and pattern
& Solo-3R & 0.7331 & \textbf{0.6177} & $-15.7$\\
Mean omits layout (pilot)
& Team+Skill & \textbf{0.9766} & 1.5204 & $+55.7$\\
\midrule
\multicolumn{5}{@{}l}{\textit{Augmentation and prediction averaging}}\\
Reflection augmentation
& Team-3 & 0.5706 & \textbf{0.4964} & $-13.0$\\
Reflection averaging
& Team-1 & 0.5244 & \textbf{0.5177} & $-1.3$\\
Rotation averaging only
& Team-1 & \textbf{0.5244} & 0.6315 & $+20.4$\\
Ensemble averaging (4 models)
& Solo+Code-2 & 0.3948 & \textbf{0.3817} & $-3.3$\\
\midrule
\multicolumn{5}{@{}l}{\textit{Models linear in source power}}\\
Green's function model (pilot)
& Solo+Code-2 & \textbf{0.7054} & 1.2268 & $+73.9$\\
Linear response to power
& Solo+S5-3 & 0.6451 & \textbf{0.6049} & $-6.2$\\
\bottomrule
\end{tabular*}
\end{table}

\begin{figure*}[t]
\centering
\subfloat[Error on each unseen package\label{fig:s5cases}]{%
  \includegraphics[width=0.49\textwidth]{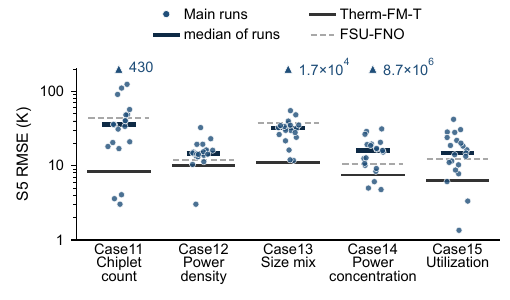}}\hfill
\subfloat[Test error by search setting\label{fig:settings}]{%
  \includegraphics[width=0.49\textwidth]{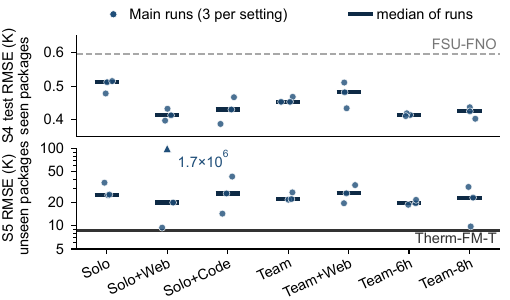}}
\caption{Test RMSE for the 21 main runs. Each dot represents one run. Blue bars mark medians. (a) All 21 models on each of five unseen packages. (b) Three runs per setting on S4 (top) and S5 (bottom). S5 axes use a log scale. Triangles label errors above the plotted range.}
\label{fig:gen}
\end{figure*}

\subsection{What Transfers to a New Task or Package?}
\label{sec:gen}

\emph{Reusing the training recipe.} The S4 winner, Solo+Code-2, also ranks first after retraining on S2 (0.1887~K) and S3 (0.3723~K). Among the 21 main recipes, 16 beat FSU-FNO on S2 and 15 on S3. Fourteen beat it on both, including eight of the 12 offline searches. Median RMSE is 0.237~K on S2 and 0.419~K on S3, compared with 0.273 and 0.464~K for FSU-FNO. On the fixed S1 designs, eight recipes beat FSU-FNO on transient prediction and none on steady prediction (Table~\ref{tab:main}).

\emph{Reusing the trained weights.} On S5, 11 of 21 models beat FSU-FNO (median 23.15 versus 23.38~K). Across the 21 submissions and nine baselines, four different agent designs each rank first on one of the five new packages (Table~\ref{tab:app_s5case}). Yet Therm-FM-T has the lowest average RMSE (8.67~K), ahead of the best main submission (Solo+Web-3, 9.45~K) and the S4 winner (14.34~K). Median errors are highest on Case11 (chiplet count, 35.7~K) and Case13 (size mix, 31.8~K, Fig.~\ref{fig:s5cases}).

Across the 21 main runs, the Spearman rank correlation between S4 and S2 test RMSE is 0.77. It is 0.89 for S4 and S3, and 0.45 for S4 and S5 (Appendix~\ref{app:results}).

\emph{Can four packages predict the winner on a fifth?} In a post hoc analysis, we select the main submission with the lowest mean RMSE on four S5 packages and score it on the fifth. Rotating the omitted package gives a mean of 11.3~K. Among the baselines this rule always selects Therm-FM-T (8.67~K). Omitting Case14 favors Team-8h-2, which scores 5.61~K on the other four and 26.48~K on Case14 (Table~\ref{tab:app_s5case}).

\emph{How often does transfer fail?} Four main submissions cross the large-error threshold on one task each (Table~\ref{tab:failures}). Three fail on S1-transient, including the S4 winner. The fourth, Solo+Web-2, scores 0.433~K on S4 but reaches $1.74\times10^{6}$~K on S5. Case14 alone accounts for over 99\% of the sum of its five package errors (Table~\ref{tab:app_s5case}).

A fresh Solo+Web search brings S5 RMSE down to 27.43~K but crosses the threshold on S1-transient (1.416~K). Repeating Solo-3 cuts S1-transient RMSE from 113.2 to 0.0048~K.

\begin{table}[t]
\centering
\caption{Large errors in main runs and their repeats (RMSE in K). A dash indicates no further repeat.}
\label{tab:failures}
\footnotesize
\setlength{\tabcolsep}{3pt}
\begin{tabular*}{\linewidth}{@{\extracolsep{\fill}}l l r r@{}}
\toprule
Run & Task & RMSE & Repeat RMSE\\
\midrule
Solo-3
& S1-transient & 113.2 & 0.0048\\
Solo+Web-2
& S5 & $1.74\times10^{6}$ & 27.43\\
Solo+Web-2R
& S1-transient & 1.416 & --\\
Solo+Code-2
& S1-transient & 0.1739 & --\\
Team-8h-2
& S1-transient & 55.96 & --\\
\bottomrule
\end{tabular*}
\end{table}

\subsection{How the Validation Objective Shapes the Search}
\label{sec:signal_results}

Solo+Web and Solo+S5 use the same code, web access, four-hour budget, and S4 training data. They differ in the fields used to rank candidates (Section~\ref{sec:signals}). On the S4 test, hidden from both groups, the three Solo+Web models score 0.397--0.433~K. The six Solo+S5 models score 0.607--12.58~K, worse than every main submission. On the S5 fields used for feedback, the ranking reverses. All six Solo+S5 models (0.43--5.72~K, median 2.14~K) outperform the best main submission (9.45~K, Table~\ref{tab:target}).

The logs show a change in the ideas agents pursued. With S4 feedback, agents often separated the mean from the spatial pattern and averaged predictions across reflections and models. With S5 feedback, they built in thermal resistance, heat spreading, and a linear response to source power.

Consider Solo+S5-3, which reached 0.43~K on the feedback fields. Each occupied cell in the input map carries its chiplet's full power. Summing these values would count the same power many times. The agent estimated power per cell from package dimensions and relative power patterns learned on S4, using a layout rule for unfamiliar patterns.

Five U-Nets use geometry, materials, and cooling to set their gates. With these gates fixed, the predicted rise is linear in recovered power. Each network adds this rise to $T_{\mathrm{amb}}+Q R_{\mathrm{conv}}$, where $T_{\mathrm{amb}}$ is ambient temperature, $Q$ is total recovered power, and $R_{\mathrm{conv}}$ is convection resistance. The model averages predictions across networks and eight symmetry views. Engineers can check whether the recovered powers sum to each chiplet's specified power and fall within its footprint.

Agents tested two implementations of a linear response to power on S4 validation data. Solo+Code-2 discarded a Green's function model after a 73.9\% increase in RMSE. Solo+S5-3 kept a different design that reduced RMSE by 6.2\% (Table~\ref{tab:design}).

\begin{table}[t]
\centering
\caption{Changing the selection objective (RMSE in K). S4 test labels are held out for every run. S5 guides selection in the upper group and tests transfer in the lower group. S1-st. and S1-tr. are steady and transient tasks. R marks a repeat and $^\dagger$ a large error.}
\label{tab:target}
\footnotesize
\setlength{\tabcolsep}{1.85pt}
\renewcommand{\arraystretch}{1.08}
\begin{tabular*}{\linewidth}{@{\extracolsep{\fill}}l cccccc@{}}
\toprule
& \multicolumn{2}{c}{Frozen S4 weights}
& \multicolumn{4}{c}{Training on each target task}\\
\cmidrule(lr){2-3}\cmidrule(lr){4-7}
Run & S5 & S4 test & S1-st. & S1-tr. & S2 & S3\\
\midrule
\multicolumn{7}{@{}l}{\textit{S5 used for model selection (six searches)}}\\
Solo+S5-1
& 3.28 & 5.988$^\dagger$ & 0.9046$^\dagger$
& 3.933$^\dagger$ & 6.755$^\dagger$ & 6.663$^\dagger$\\
Solo+S5-2
& 4.74 & 12.58$^\dagger$ & 2009$^\dagger$
& 19.11$^\dagger$ & 17.46$^\dagger$ & 15.98$^\dagger$\\
Solo+S5-3
& 0.43 & 0.6068 & 136.4$^\dagger$
& 0.3064$^\dagger$ & 2.394 & 1.298\\
Solo+S5-1R
& 5.72 & 0.6515 & 4.008$^\dagger$
& 0.0055 & 0.3531 & 0.5780\\
Solo+S5-2R
& 1.00 & 0.8229 & 4589$^\dagger$
& 0.0188 & 0.5044 & 0.8263\\
Solo+S5-3R
& 0.49 & 0.6893 & 0.6945$^\dagger$
& 2.106$^\dagger$ & 56.10$^\dagger$ & 41.90$^\dagger$\\
\midrule
\multicolumn{7}{@{}l}{\textit{S5 held out during model development}}\\
Solo+Web median
& 19.96 & 0.4132 & 0.0236 & 0.0066 & 0.2509 & 0.4017\\
All 21, median
& 23.15 & 0.4342 & 0.0236 & 0.0066 & 0.2370 & 0.4193\\
All 21, task best
& 9.45 & 0.3874 & 0.0087 & 0.0023 & 0.1887 & 0.3723\\
Therm-FM-T
& 8.67 & 1.050 & 0.0321 & 0.0176 & 0.5752 & 0.9105\\
\bottomrule
\end{tabular*}
\end{table}

\subsection{Resources and Researcher Involvement}
\label{sec:ablation}

\emph{Search settings.} All three searches in each of the seven main settings beat FSU-FNO on S4 (Fig.~\ref{fig:settings}). The 15 searches with four-hour budgets logged 2.71--3.95 active hours (Table~\ref{tab:app_rmse}). Solo+Web has the lowest median (0.413~K). Solo+Code produced the best individual model, but its three runs span 0.387--0.467~K, nearly as wide as the range of medians across settings (0.413--0.512~K).

Team members can work in parallel. In the four-hour Team and Team+Web runs, summed agent time was 1.64--2.22 times the shared active time in Eq.~\eqref{eq:active}. For offline teams, median S4 RMSE fell from 0.453~K at four hours to 0.414~K at six hours and rose to 0.425~K at eight hours.

\emph{Three interventions.}\label{sec:interventions}
Two changed how a four-hour team made decisions. The third changed an existing model directly.

\emph{Researcher checkpoints (Team+Human).} At each of three checkpoints, the team presented a choice, validation scores, time spent, and estimated costs. The researcher approved the team's recommendation each time (Table~\ref{tab:app_questions}, Appendix~\ref{app:human}). The resulting model scored 0.460~K on S4 and 14.57~K on S5.

\emph{Revising instructions (Team+Skill).} The agents could edit their own research instructions~\cite{aide2}. They made six revisions and reverted the last after a controlled comparison. The model scored 0.442~K on S4 and 28.25~K on S5.

\emph{Editing weights (Weight edit).} Following~\cite{wsp}, gpt-6-astra retrained the Solo+Web-1 recipe, inspected weights and training activations, and tested four edits on S4 validation data. Scaling two nearly identical units in the final temperature layer by $63/64$ reduced RMSE by 0.038\%. The other three edits increased it. The edited model scored 0.395~K on S4 and 21.92~K on S5. For S1--S3 the agent selected edits on each task's validation split (Appendix~\ref{app:edit}).

\begin{table}[t]
\centering
\caption{Three decisions in Team+Human. The researcher accepted each recommendation. Times measure active work.}
\label{tab:app_questions}
\footnotesize
\setlength{\tabcolsep}{3pt}
\renewcommand{\arraystretch}{1.23}
\begin{tabular*}{\linewidth}{@{\extracolsep{\fill}}
>{\raggedright\arraybackslash}p{0.20\columnwidth}
>{\raggedright\arraybackslash}p{0.33\columnwidth}
>{\raggedright\arraybackslash}p{0.37\columnwidth}@{}}
\toprule
Decision & Researcher's choice & Alternative\\
\midrule
Architecture\newline (61.0 min)
& Test specialized models
& Use one shared model and a simpler objective\\
\addlinespace[2pt]
Training allocation\newline (122.2 min)
& Compare longer refinement schedules
& Train with full augmentation and two seeds\\
\addlinespace[2pt]
Training or replication\newline (180.3 min)
& Train both the candidate and its control longer
& Repeat the best schedule and average the models\\
\bottomrule
\end{tabular*}
\end{table}

\section{Discussion}
\label{sec:discussion}

\textbf{Which research decisions did the agents make?}
The prompt sets a procedure for proposing hypotheses and revising them. The agents choose the hypotheses, design controls, and decide when to change direction. In Team-1, a count of recurring layouts led the team to drop a lookup model. For that team's model, averaging reflected views reduced validation error, while averaging rotated views increased it. These decisions give the next researcher a starting point. For example, when a new package changes the aspect ratio, the researcher can test which transformations still preserve the relation between power and temperature.

\textbf{Which error matters to a designer?}
On the five unseen packages, three different models lead among the nine baselines and 21 main submissions. Therm-FM-T achieves the lowest field RMSE (8.67~K). Solo+Web-3 has the lowest peak-temperature error (8.40~K), and Team-8h-2 the lowest MAE at the 50 hottest pixels (6.23~K, Table~\ref{tab:app_s5}). A model can predict the right peak at the wrong location. For thermal limits, designers can measure how often a model misses a violation. For cooling placement, they can check errors around the hot spots.

\textbf{Which packages should guide the search?}
Consider all 30 frozen models together in the analysis of Table~\ref{tab:app_s5case}. Selecting on four packages favors Therm-FM-T in four of five folds. The exception is the fold that omits Case14, where power is concentrated on one chiplet. It selects Team-8h-2, whose RMSE on Case14 is 4.7 times its average on the other four. Engineers expecting concentrated loads can include such examples in validation and reserve other packages with similar loads for testing.

\textbf{What should engineers check before deployment?}
Physical checks complement error metrics~\cite{physaudit}. For example, engineers can vary cooling at fixed power and compare the predicted response with a thermal simulation.

\section{Conclusion}
\label{sec:conclusion}
ThermArena shows that agents can take a thermal modeling problem from a fixed objective through hypothesis testing to a trained predictor. All 21 main searches beat nine human-designed baselines on 3,000 held-out fields. Even the highest RMSE among the 21 models (0.515~K) was below that of a four-model FSU-FNO ensemble (0.533~K). Fourteen designs beat the strongest baseline after retraining on both the layout and material tasks. On new packages, the choice of metric changed the winner. Engineers can steer automated research by specifying the errors that matter, choosing representative validation cases, and checking the selected design under deployment constraints. We will release the logs, data, code, and models.

\section*{Content Generated by AI}
Agents running gpt-6.1-sol and gpt-6-astra produced the predictors, code, and logs evaluated in Section~\ref{sec:exp}. Language models assisted with scripts for tables and figures. Codex (GPT-6) assisted with manuscript revision and numerical checks. The authors verified reported numbers against result files and take responsibility for the content.

\clearpage
\begingroup
\IEEEtriggeratref{20}
\linespread{0.943}\selectfont
\bibliographystyle{IEEEtran}
\bibliography{references}
\endgroup

\clearpage
\appendices
\raggedbottom
\apphead{Appendices A--F}
\pagestyle{thermappendix}
\begingroup
\linespread{0.965}\selectfont
\setlength{\abovedisplayskip}{3pt}
\setlength{\belowdisplayskip}{3pt}
\setlength{\abovedisplayshortskip}{2pt}
\setlength{\belowdisplayshortskip}{2pt}
\section{Run Names and Hardware}
\label{app:names}
\label{app:conduct}
A number identifies the search within a setting. For example, Solo+Code-2 is the second Solo+Code search. An R marks a new search with fresh seeds in a clean workspace. Names in parentheses below identify the corresponding logs.

\noindent\emph{Single agent.} Solo (SA0), Solo+Web (SA1), Solo+Code (SA2), and Solo+S5 (SA3).

\noindent\emph{Four roles.} Team (MA0), Team+Web (MA1), Team-6h (MA0-6h), and Team-8h (MA0-8h).

\noindent\emph{Interventions.} Team+Human (MA0-3questions), Team+Skill (MA0-RSI), and Weight edit (Astra).

\textbf{Hardware.} The cluster assigned jobs to NVIDIA RTX PRO 6000 Blackwell (96~GB), L40 (48~GB), Quadro RTX 6000 (24~GB), and RTX A5500 (24~GB) GPUs and to CPU nodes.

\section{FSU-FNO}
\label{app:fsufno}
FSU-FNO predicts a temperature at each point of a $64\times64$ grid. A pointwise linear layer maps the inputs to 36 channels. Six Fourier blocks process the field, and two pointwise layers with 128 hidden units produce one output per point. Block $l$ computes
\begin{equation}
h_l=\mathcal{K}_l(x_l)+W_l\,x_l,\qquad x_{l+1}=\mathrm{ReLU}\bigl(h_l+U_l(h_l)\bigr),
\label{eq:fsufno}
\end{equation}
where $W_l$ is a $1\times1$ convolution and $\mathcal{K}_l$ sums two one-dimensional spectral convolutions, one per grid axis. Each has separate weights for the 10 lowest and 10 highest frequencies. In the first three blocks $U_l=0$. In the last three, a U-Net branch $U_l$ refines the combined field $h_l$. It downsamples three times using stride-2 $3\times3$ convolutions, batch normalization, and leaky ReLU. Transposed convolutions and skip connections restore the resolution. The S4 model has seven input channels and 2,320,241 parameters.

We follow the U-FNO schedule on OpenTherm. Adam trains the model for 100 epochs with batches of 20 and weight decay of $10^{-4}$. The learning rate starts at $10^{-3}$ and decays by a factor of 0.9 every two epochs. We standardize inputs and labels using training statistics, with separate statistics per input channel on S4. In normalized units, the loss is
\begin{equation}
\mathcal{L}=\mathrm{MSE}(\hat T,T)+\lambda\,\bigl\langle\,\lvert\mathcal{F}(\hat T)-\mathcal{F}(T)\rvert\,\bigr\rangle,\qquad \lambda=0.1,
\label{eq:fsuloss}
\end{equation}
where $\mathcal{F}$ is the two-dimensional real Fourier transform over the grid and $\langle\cdot\rangle$ averages over frequencies and fields. The spectral term penalizes the magnitude of each Fourier residual linearly. Compared with a squared penalty, it gives small residuals more relative weight.

\section{Training Recipe of Solo+Code-2}
\label{app:bestmodel}
Solo+Code-2 trains four networks (Appendix~\ref{app:architectures}). Each trains for 180 epochs with MSE, then switches to per-field RMSE. Refinement lasts 100 epochs for the plain FiLM U-Net and 30 for each of the other three. All four use AdamW, batches of 32, and 32-bit floating-point arithmetic. Training uses rotations and reflections, swapping coordinate channels when axes switch. The agent selects each network's checkpoint by RMSE on the full S4 validation set. The ensemble has 27,033,480 parameters and gives equal weight to all 32 predictions (four networks, eight views each).

\par\endgroup
\newpage
\section{Researcher Checkpoints}
\label{app:human}
At each of the three checkpoints in Table~\ref{tab:app_questions}, the team reported all six validation metrics for the current candidates, active time used, and estimated cost of each option. The researcher replied with the option number alone.

\section{Weight Edit}
\label{app:edit}
Following weight-space programming~\cite{wsp}, the agent retrained the two networks in Solo+Web-1 and inspected their weights and training activations. It applied each edit directly, without a gradient update, and compared the result with the untouched pair on the full S4 validation set (Table~\ref{tab:app_edits}). Only the last edit reduced RMSE. It scales two nearly identical units in one network's final temperature layer by $63/64$. On S1--S3, the agent retrained the recipe and selected edits separately on each task's validation split. Tables~\ref{tab:app_rmse}--\ref{tab:app_s5case} report the resulting models under Weight edit.

\begin{table}[H]
\centering
\caption{Candidate weight edits evaluated on S4 validation (two-network ensemble, four reflection views). The untouched pair has RMSE 0.392151~K; $\Delta$ is measured against the untouched pair evaluated on the same machine.}
\label{tab:app_edits}
\footnotesize
\setlength{\tabcolsep}{2.5pt}
\begin{tabular*}{\linewidth}{@{\extracolsep{\fill}}l c l r r@{}}
\toprule
Edit & Weights & Change & RMSE (K) & $\Delta$ (K)\\
\midrule
Halve a border channel & 4 & $\times0.5$ & 0.392208 & $+5.75\times10^{-5}$\\
Raise a decoder bias & 1 & $+0.125$ & 0.392322 & $+1.71\times10^{-4}$\\
Boost a fine skip path & 32 & $\times65/64$ & 0.392268 & $+1.17\times10^{-4}$\\
Scale near-duplicate units & 2 & $\times63/64$ & 0.392000 & \textbf{$-1.50\times10^{-4}$}\\
\bottomrule
\end{tabular*}
\end{table}

\section{Excerpts of Research Decisions}
\label{app:quotes}
Box~A1 reproduces five log messages verbatim. The last compares a shared model with the specialized models (factorized experts) that the team had recommended. Both designs used one view in this comparison.

{\tcbset{before upper={\linespread{1.16}\selectfont}}
\begin{promptbox}{Box A1: Excerpts of research decisions (verbatim)}
\textbf{Team-1, Reviewer:} Found blocking PBS-script rewrite bug; Engineer reports it fixed.\\[2pt]
\textbf{Team-1, Researcher:} The geometry-bank direction is rejected: only 2.5\% of validation inputs match training geometry keys.\\[2pt]
\textbf{Team-1, Reviewer:} The coordinate transformation proposal is sound, but available offline evidence does not prove exact D4 physics. Start with flip-only symmetry, then compare D4 using all six complete-validation metrics.\\[2pt]
\textbf{Solo-3R, single agent:} After three trials without improving the leading design, I'm shifting priority to the seven-channel bulk model, boundary treatment, and affine resistance.\\[2pt]
\textbf{Team+Human, lead agent:} The shared control finished at 0.5785 K RMSE, slightly better than the factorized model's 0.5930 K. The pilot's architectural accuracy advantage therefore did not survive the larger comparison.
\end{promptbox}
}

\onecolumn
\apphead{Appendix G\quad Complete Results}
\section{Complete Results}
\label{app:results}
Tables~\ref{tab:app_rmse}--\ref{tab:app_s5case} report nine baselines and all 32 runs. S1-steady uses IND-8C and S1-transient uses HS-SC. Only the six Solo+S5 searches use S5 for model selection.

\pdfbookmark[2]{RMSE on all six tasks}{results-rmse}
\begin{table}[H]
\centering
\caption{RMSE (K) for all six tasks. S5 is a development score for Solo+S5 and a held-out score otherwise. Active gives shared work hours (Eq.~\eqref{eq:active}). GPU h covers final S4 training (fine-tuning for Therm-FM). Params counts S4 model parameters. R marks a fresh search.}
\label{tab:app_rmse}
\small
\renewcommand{\arraystretch}{1.24}
\setlength{\tabcolsep}{3pt}
\begin{tabular*}{\linewidth}{@{\extracolsep{\fill}}l r r rrrrrr r@{}}
\toprule
\textcolor{promptframe}{\textbf{Model / run}} & \textcolor{promptframe}{\textbf{Active}} & \textcolor{promptframe}{\textbf{GPU h}} & \textcolor{promptframe}{\textbf{S1-steady}} & \textcolor{promptframe}{\textbf{S1-transient}} & \textcolor{promptframe}{\textbf{S2}} & \textcolor{promptframe}{\textbf{S3}} & \textcolor{promptframe}{\textbf{S4}} & \textcolor{promptframe}{\textbf{S5}} & \textcolor{promptframe}{\textbf{Params}}\\
\midrule
FNO & -- & 0.52 & 0.0252 & 0.0932 & 0.8284 & 0.9619 & 1.2912 & 42.18 & 11{,}975{,}009\\
U-Net & -- & 0.24 & 0.0773 & 0.0354 & 0.7375 & 0.8432 & 1.2713 & 18.85 & 5{,}062{,}125\\
DeepOHeat & -- & 0.07 & 0.0574 & 0.8880 & 3.7055 & 3.9699 & 4.7394 & 23.97 & 7{,}916{,}289\\
U-FNO & -- & 3.24 & 0.0181 & 0.0246 & 0.4442 & 0.6700 & 0.9391 & 28.15 & 5{,}104{,}049\\
SAU-FNO & -- & 6.19 & 0.0343 & 0.0278 & 0.5336 & 0.7078 & 0.9532 & 26.12 & 5{,}108{,}045\\
Therm-FM-T & -- & 0.92 & 0.0321 & 0.0176 & 0.5752 & 0.9105 & 1.0496 & 8.67 & 20{,}747{,}570\\
Therm-FM-B & -- & 1.83 & 0.0192 & 0.0110 & 0.4610 & 0.7215 & 0.8462 & 13.06 & 157{,}630{,}538\\
Therm-FM-L & -- & 3.06 & 0.0109 & 0.0087 & 0.3536 & 0.7366 & 0.8113 & 15.34 & 628{,}377{,}002\\
FSU-FNO & -- & 4.94 & 0.0067 & 0.0054 & 0.2728 & 0.4642 & 0.5951 & 23.38 & 2{,}320{,}241\\
\midrule
Solo-1 & 3.84 & 0.74 & 0.0332 & 0.0058 & 0.2569 & 0.4600 & 0.4784 & 36.09 & 20{,}729{,}218\\
Solo-2 & 3.83 & 0.86 & 0.0365 & 0.0056 & 0.2846 & 0.4613 & 0.5120 & 24.83 & 7{,}080{,}516\\
Solo-3 & 2.71 & 0.89 & 0.0565 & 113.2 & 0.5024 & 0.6379 & 0.5154 & 25.31 & 8{,}325{,}978\\
Solo-3R & 3.83 & 0.40 & 0.0082 & 0.0048 & 0.3119 & 0.4846 & 0.5110 & 9.41 & 13{,}793{,}412\\
\addlinespace[3pt]
Solo+Web-1 & 3.77 & 0.59 & 0.0099 & 0.0034 & 0.1923 & 0.3891 & 0.3974 & 19.96 & 3{,}010{,}155\\
Solo+Web-2 & 3.81 & 3.27 & 0.0236 & 0.0066 & 0.2509 & 0.4314 & 0.4327 & $1.74\times10^{6}$ & 179{,}185{,}303\\
Solo+Web-2R & 3.77 & 1.01 & 0.0666 & 1.4163 & 0.3455 & 0.4449 & 0.4624 & 27.43 & 11{,}706{,}630\\
Solo+Web-3 & 3.95 & 0.69 & 0.0347 & 0.0129 & 0.2574 & 0.4017 & 0.4132 & 9.45 & 18{,}241{,}595\\
\addlinespace[3pt]
Solo+Code-1 & 3.70 & 1.23 & 0.1235 & 0.0037 & 0.2562 & 0.4831 & 0.4672 & 43.37 & 16{,}569{,}327\\
Solo+Code-2 & 3.75 & 2.08 & 0.0108 & 0.1739 & 0.1887 & 0.3723 & 0.3874 & 14.34 & 27{,}033{,}480\\
Solo+Code-3 & 3.52 & 1.12 & 0.0153 & 0.0081 & 0.2256 & 0.4006 & 0.4305 & 26.22 & 5{,}146{,}566\\
\addlinespace[3pt]
Team-1 & 3.76 & 0.82 & 0.0087 & 0.0031 & 0.2370 & 0.4768 & 0.4683 & 27.05 & 8{,}750{,}046\\
Team-2 & 3.67 & 2.18 & 0.0380 & 0.0110 & 0.2360 & 0.4403 & 0.4534 & 21.74 & 53{,}284{,}890\\
Team-3 & 3.77 & 1.31 & 0.0151 & 0.0037 & 0.2100 & 0.4075 & 0.4533 & 22.18 & 7{,}425{,}198\\
\addlinespace[3pt]
Team+Web-1 & 3.54 & 0.69 & 0.0347 & 0.0040 & 0.2756 & 0.4678 & 0.4819 & 19.57 & 9{,}237{,}766\\
Team+Web-2 & 3.83 & 0.39 & 0.0358 & 0.0043 & 0.2951 & 0.5108 & 0.5111 & 26.30 & 13{,}369{,}983\\
Team+Web-3 & 3.72 & 0.38 & 0.0288 & 0.0076 & 0.2481 & 0.4193 & 0.4342 & 33.61 & 3{,}440{,}322\\
\addlinespace[3pt]
Team-6h-1 & 5.75 & 1.45 & 0.0174 & 0.0089 & 0.2275 & 0.4119 & 0.4142 & 19.55 & 5{,}839{,}224\\
Team-6h-2 & 5.92 & 2.30 & 0.0197 & 0.0083 & 0.2257 & 0.4097 & 0.4192 & 18.70 & 19{,}672{,}504\\
Team-6h-3 & 5.86 & 1.56 & 0.0202 & 0.0023 & 0.2017 & 0.3978 & 0.4109 & 21.63 & 23{,}013{,}646\\
\addlinespace[3pt]
Team-8h-1 & 7.80 & 0.99 & 0.0189 & 0.0233 & 0.3964 & 0.4710 & 0.4373 & 23.15 & 2{,}448{,}322\\
Team-8h-2 & 7.73 & 0.73 & 0.0382 & 55.9553 & 0.2367 & 0.4109 & 0.4251 & 9.78 & 15{,}879{,}470\\
Team-8h-3 & 7.61 & 3.82 & 0.0135 & 0.0038 & 0.2193 & 0.3839 & 0.4029 & 31.81 & 30{,}150{,}495\\
\midrule
Solo+S5-1 & 3.65 & 0.54 & 0.9046 & 3.9332 & 6.7547 & 6.6630 & 5.9875 & 3.28 & 409{,}794\\
Solo+S5-1R & 3.73 & 0.10 & 4.0078 & 0.0055 & 0.3531 & 0.5780 & 0.6515 & 5.72 & 733{,}838\\
Solo+S5-2 & 3.73 & 0.10 & 2{,}008.7 & 19.1104 & 17.4632 & 15.9807 & 12.5811 & 4.74 & 60\\
Solo+S5-2R & 3.99 & 0.26 & 4{,}588.6 & 0.0188 & 0.5044 & 0.8263 & 0.8229 & 1.00 & 990{,}070\\
Solo+S5-3 & 3.62 & 0.47 & 136.4 & 0.3064 & 2.3940 & 1.2976 & 0.6068 & 0.43 & 17{,}010{,}240\\
Solo+S5-3R & 3.95 & 0.07 & 0.6945 & 2.1062 & 56.0981 & 41.8960 & 0.6893 & 0.49 & 30{,}221\\
\midrule
Team+Human & 3.79 & 0.49 & 0.0281 & 0.0322 & 0.2741 & 0.4486 & 0.4598 & 14.57 & 1{,}804{,}338\\
Team+Skill & 3.89 & 0.73 & 0.0200 & 0.0037 & 0.2240 & 0.4115 & 0.4416 & 28.25 & 2{,}294{,}819\\
Weight edit & -- & 1.18 & 0.0100 & 0.0034 & 0.1927 & 0.3873 & 0.3950 & 21.92 & 3{,}010{,}155\\
\bottomrule
\end{tabular*}
\end{table}

\clearpage
\pdfbookmark[2]{S4 test metrics}{results-S4}
\begin{table}[H]
\centering
\caption{Held-out S4 performance on 3,000 fields. Peak error compares the two maxima. Top-50 MAE uses the 50 hottest simulated pixels in each field. Errors are in kelvin and $R^2$ is dimensionless.}
\label{tab:app_s4}
\small
\renewcommand{\arraystretch}{1.40}
\setlength{\tabcolsep}{3pt}
\begin{tabular*}{0.95\linewidth}{@{\extracolsep{\fill}}l rrrrrr@{}}
\toprule
\textcolor{promptframe}{\textbf{Model / run}} & \textcolor{promptframe}{\textbf{RMSE}} & \textcolor{promptframe}{\textbf{MAE}} & \textcolor{promptframe}{\textbf{$R^2$}} & \textcolor{promptframe}{\textbf{MaxAE}} & \textcolor{promptframe}{\textbf{Peak error}} & \textcolor{promptframe}{\textbf{Top-50 MAE}}\\
\midrule
FNO & 1.2912 & 0.9939 & 0.9977 & 5.4362 & 0.6361 & 0.6929\\
U-Net & 1.2713 & 0.9764 & 0.9978 & 7.0174 & 0.8183 & 0.8383\\
DeepOHeat & 4.7394 & 3.9033 & 0.9699 & 11.7546 & 4.7950 & 5.9236\\
U-FNO & 0.9391 & 0.7237 & 0.9988 & 5.0106 & 0.5180 & 0.5727\\
SAU-FNO & 0.9532 & 0.7394 & 0.9988 & 4.1366 & 0.6504 & 0.6826\\
Therm-FM-T & 1.0496 & 0.7940 & 0.9985 & 4.8432 & 0.5989 & 0.6426\\
Therm-FM-B & 0.8462 & 0.6180 & 0.9990 & 4.2598 & 0.4095 & 0.4614\\
Therm-FM-L & 0.8113 & 0.5852 & 0.9991 & 4.0345 & 0.3696 & 0.4314\\
FSU-FNO & 0.5951 & 0.4604 & 0.9995 & 2.6158 & 0.3554 & 0.3700\\
\midrule
Solo-1 & 0.4784 & 0.3281 & 0.9997 & 2.5357 & 0.1784 & 0.2051\\
Solo-2 & 0.5120 & 0.3553 & 0.9996 & 2.7036 & 0.1938 & 0.2223\\
Solo-3 & 0.5154 & 0.3600 & 0.9996 & 2.6520 & 0.1994 & 0.2290\\
Solo-3R & 0.5110 & 0.3650 & 0.9996 & 2.6473 & 0.2182 & 0.2411\\
\addlinespace[3pt]
Solo+Web-1 & 0.3974 & 0.2684 & 0.9998 & 2.1420 & 0.1399 & 0.1602\\
Solo+Web-2 & 0.4327 & 0.2965 & 0.9997 & 2.2864 & 0.1590 & 0.1818\\
Solo+Web-2R & 0.4624 & 0.3211 & 0.9997 & 2.4045 & 0.1745 & 0.2020\\
Solo+Web-3 & 0.4132 & 0.2836 & 0.9997 & 2.1731 & 0.1498 & 0.1720\\
\addlinespace[3pt]
Solo+Code-1 & 0.4672 & 0.3322 & 0.9997 & 2.3700 & 0.2020 & 0.2230\\
Solo+Code-2 & 0.3874 & 0.2610 & 0.9998 & 2.0488 & 0.1310 & 0.1526\\
Solo+Code-3 & 0.4305 & 0.2985 & 0.9997 & 2.2105 & 0.1628 & 0.1880\\
\addlinespace[3pt]
Team-1 & 0.4683 & 0.3219 & 0.9997 & 2.5250 & 0.1882 & 0.2125\\
Team-2 & 0.4534 & 0.3107 & 0.9997 & 2.3979 & 0.1672 & 0.1938\\
Team-3 & 0.4533 & 0.3117 & 0.9997 & 2.3714 & 0.1798 & 0.2043\\
\addlinespace[3pt]
Team+Web-1 & 0.4819 & 0.3365 & 0.9997 & 2.5366 & 0.1862 & 0.2111\\
Team+Web-2 & 0.5111 & 0.3549 & 0.9996 & 2.9110 & 0.2071 & 0.2320\\
Team+Web-3 & 0.4342 & 0.2937 & 0.9997 & 2.3860 & 0.1497 & 0.1732\\
\addlinespace[3pt]
Team-6h-1 & 0.4142 & 0.2807 & 0.9998 & 2.1999 & 0.1468 & 0.1699\\
Team-6h-2 & 0.4192 & 0.2827 & 0.9997 & 2.3000 & 0.1419 & 0.1646\\
Team-6h-3 & 0.4109 & 0.2736 & 0.9997 & 2.2536 & 0.1424 & 0.1651\\
\addlinespace[3pt]
Team-8h-1 & 0.4373 & 0.3046 & 0.9997 & 2.2943 & 0.1758 & 0.1978\\
Team-8h-2 & 0.4251 & 0.2992 & 0.9997 & 2.1799 & 0.1685 & 0.1898\\
Team-8h-3 & 0.4029 & 0.2742 & 0.9998 & 2.1366 & 0.1371 & 0.1608\\
\midrule
Solo+S5-1 & 5.9875 & 5.6625 & 0.9237 & 11.8344 & 6.7787 & 7.2075\\
Solo+S5-1R & 0.6515 & 0.4847 & 0.9994 & 3.1911 & 0.3688 & 0.3978\\
Solo+S5-2 & 12.5811 & 12.0109 & 0.6930 & 21.1267 & 16.5472 & 15.3889\\
Solo+S5-2R & 0.8229 & 0.6238 & 0.9991 & 3.6844 & 0.4685 & 0.4998\\
Solo+S5-3 & 0.6068 & 0.4349 & 0.9995 & 2.8638 & 0.3660 & 0.3893\\
Solo+S5-3R & 0.6893 & 0.5022 & 0.9993 & 3.2291 & 0.5620 & 0.5483\\
\midrule
Team+Human & 0.4598 & 0.3197 & 0.9997 & 2.4705 & 0.1763 & 0.2012\\
Team+Skill & 0.4416 & 0.3063 & 0.9997 & 2.3616 & 0.1739 & 0.1955\\
Weight edit & 0.3950 & 0.2665 & 0.9998 & 2.1293 & 0.1387 & 0.1582\\
\bottomrule
\end{tabular*}
\end{table}

\clearpage
\pdfbookmark[2]{S5 metrics}{results-S5}
\begin{table}[H]
\centering
\caption{S5 metrics on 5,000 fields. Solo+S5 reports development scores on the fields used for model selection. All other rows report test scores on unseen packages. Errors are in kelvin and $R^2$ is dimensionless.}
\label{tab:app_s5}
\small
\renewcommand{\arraystretch}{1.40}
\setlength{\tabcolsep}{3pt}
\begin{tabular*}{0.95\linewidth}{@{\extracolsep{\fill}}l rrrrrr@{}}
\toprule
\textcolor{promptframe}{\textbf{Model / run}} & \textcolor{promptframe}{\textbf{RMSE}} & \textcolor{promptframe}{\textbf{MAE}} & \textcolor{promptframe}{\textbf{$R^2$}} & \textcolor{promptframe}{\textbf{MaxAE}} & \textcolor{promptframe}{\textbf{Peak error}} & \textcolor{promptframe}{\textbf{Top-50 MAE}}\\
\midrule
FNO & 42.18 & 39.36 & $-1.6429$ & 65.92 & 59.92 & 39.71\\
U-Net & 18.85 & 17.37 & 0.3776 & 32.43 & 24.02 & 18.06\\
DeepOHeat & 23.97 & 23.14 & 0.0759 & 33.43 & 25.62 & 24.08\\
U-FNO & 28.15 & 27.06 & $-0.2399$ & 39.49 & 31.63 & 26.65\\
SAU-FNO & 26.12 & 25.06 & $-0.1239$ & 36.36 & 31.79 & 26.90\\
Therm-FM-T & 8.67 & 8.00 & 0.9101 & 15.53 & 10.45 & 9.05\\
Therm-FM-B & 13.06 & 12.34 & 0.6921 & 21.29 & 16.74 & 15.75\\
Therm-FM-L & 15.34 & 14.63 & 0.6835 & 24.09 & 17.12 & 13.77\\
FSU-FNO & 23.38 & 22.01 & 0.1265 & 37.60 & 33.08 & 26.87\\
\midrule
Solo-1 & 36.09 & 31.34 & $-1.9045$ & 75.29 & 69.64 & 44.35\\
Solo-2 & 24.83 & 23.42 & 0.0427 & 39.16 & 34.62 & 27.63\\
Solo-3 & 25.31 & 23.61 & 0.0966 & 41.77 & 38.67 & 32.08\\
Solo-3R & 9.41 & 7.72 & 0.8631 & 19.91 & 14.37 & 9.23\\
\addlinespace[3pt]
Solo+Web-1 & 19.96 & 19.14 & 0.5145 & 30.00 & 24.95 & 20.59\\
Solo+Web-2 & $1.74\times10^{6}$ & $1.49\times10^{6}$ & $-1.56\times10^{10}$ & $3.55\times10^{6}$ & $3.41\times10^{6}$ & $1.17\times10^{6}$\\
Solo+Web-2R & 27.43 & 26.93 & $-1.0065$ & 36.73 & 34.80 & 34.78\\
Solo+Web-3 & 9.45 & 9.23 & 0.8553 & 12.83 & 8.40 & 8.45\\
\addlinespace[3pt]
Solo+Code-1 & 43.37 & 36.21 & $-4.8121$ & 134.4 & 125.5 & 27.34\\
Solo+Code-2 & 14.34 & 13.63 & 0.7562 & 21.55 & 17.48 & 15.30\\
Solo+Code-3 & 26.22 & 25.27 & 0.0408 & 38.53 & 34.82 & 29.62\\
\addlinespace[3pt]
Team-1 & 27.05 & 26.00 & 0.1004 & 40.99 & 33.90 & 27.18\\
Team-2 & 21.74 & 20.96 & 0.4007 & 31.98 & 28.19 & 23.86\\
Team-3 & 22.18 & 21.43 & 0.2726 & 34.74 & 24.41 & 22.99\\
\addlinespace[3pt]
Team+Web-1 & 19.57 & 18.48 & 0.4184 & 30.48 & 27.20 & 22.84\\
Team+Web-2 & 26.30 & 25.46 & $-0.3779$ & 35.64 & 27.30 & 25.55\\
Team+Web-3 & 33.61 & 32.53 & $-1.2039$ & 48.23 & 41.48 & 30.26\\
\addlinespace[3pt]
Team-6h-1 & 19.55 & 18.48 & 0.4874 & 30.95 & 26.10 & 19.70\\
Team-6h-2 & 18.70 & 17.49 & 0.4944 & 27.90 & 23.35 & 19.04\\
Team-6h-3 & 21.63 & 20.76 & 0.4224 & 32.54 & 28.68 & 25.27\\
\addlinespace[3pt]
Team-8h-1 & 23.15 & 22.21 & 0.2054 & 34.59 & 31.53 & 26.96\\
Team-8h-2 & 9.78 & 8.47 & 0.8085 & 19.03 & 10.99 & 6.23\\
Team-8h-3 & 31.81 & 30.85 & $-0.4585$ & 45.27 & 39.90 & 33.84\\
\midrule
Solo+S5-1 & 3.28 & 2.83 & 0.9833 & 7.55 & 2.90 & 3.17\\
Solo+S5-1R & 5.72 & 5.37 & 0.9528 & 10.14 & 5.93 & 5.90\\
Solo+S5-2 & 4.74 & 4.46 & 0.9617 & 9.07 & 5.96 & 6.09\\
Solo+S5-2R & 1.00 & 0.82 & 0.9987 & 3.18 & 1.26 & 1.40\\
Solo+S5-3 & 0.43 & 0.31 & 0.9997 & 2.07 & 0.48 & 0.52\\
Solo+S5-3R & 0.49 & 0.36 & 0.9997 & 2.31 & 0.55 & 0.61\\
\midrule
Team+Human & 14.57 & 13.03 & 0.7518 & 26.22 & 20.84 & 15.15\\
Team+Skill & 28.25 & 27.36 & 0.0113 & 40.34 & 35.95 & 30.69\\
Weight edit & 21.92 & 20.88 & 0.4236 & 33.96 & 30.08 & 24.52\\
\bottomrule
\end{tabular*}
\end{table}

\clearpage
\pdfbookmark[2]{S5 RMSE by package}{results-s5case}
\begin{table}[H]
\centering
\caption{S5 RMSE (K) by package, with 1,000 fields per case. Each column identifies the change in package design. Solo+S5 uses these fields for selection. All other rows report held-out results.}
\label{tab:app_s5case}
\small
\renewcommand{\arraystretch}{1.18}
\setlength{\tabcolsep}{3pt}
\begin{tabular*}{0.95\linewidth}{@{\extracolsep{\fill}}l rrrrr@{}}
\toprule
\textcolor{promptframe}{\textbf{Model / run}} & \textcolor{promptframe}{\shortstack[r]{\textbf{Case11}\\Chiplet count}} & \textcolor{promptframe}{\shortstack[r]{\textbf{Case12}\\Power density}} & \textcolor{promptframe}{\shortstack[r]{\textbf{Case13}\\Size mix}} & \textcolor{promptframe}{\shortstack[r]{\textbf{Case14}\\Power concentration}} & \textcolor{promptframe}{\shortstack[r]{\textbf{Case15}\\Utilization}}\\
\midrule
FNO & 94.58 & 20.02 & 50.96 & 20.19 & 25.12\\
U-Net & 16.17 & 3.25 & 40.36 & 17.44 & 17.05\\
DeepOHeat & 4.79 & 20.76 & 10.01 & 44.63 & 39.69\\
U-FNO & 59.79 & 6.21 & 15.68 & 19.17 & 39.91\\
SAU-FNO & 55.46 & 4.71 & 37.18 & 9.88 & 23.38\\
Therm-FM-T & 8.42 & 9.94 & 11.17 & 7.50 & 6.33\\
Therm-FM-B & 4.48 & 15.33 & 9.03 & 18.07 & 18.36\\
Therm-FM-L & 6.15 & 13.05 & 12.76 & 18.80 & 25.92\\
FSU-FNO & 44.19 & 12.04 & 37.76 & 10.47 & 12.45\\
\midrule
Solo-1 & 110.8 & 13.11 & 31.81 & 8.40 & 16.36\\
Solo-2 & 49.02 & 13.54 & 37.18 & 16.64 & 7.79\\
Solo-3 & 33.79 & 15.58 & 48.36 & 10.11 & 18.71\\
Solo-3R & 5.23 & 11.51 & 20.96 & 5.24 & 4.13\\
\addlinespace[3pt]
Solo+Web-1 & 20.49 & 15.25 & 29.68 & 19.55 & 14.84\\
Solo+Web-2 & 429.6 & 14.62 & $1.74\times10^{4}$ & $8.67\times10^{6}$ & 30.57\\
Solo+Web-2R & 13.27 & 21.09 & 3.60 & 90.66 & 8.56\\
Solo+Web-3 & 3.60 & 11.30 & 11.75 & 19.24 & 1.35\\
\addlinespace[3pt]
Solo+Code-1 & 124.5 & 19.44 & 26.27 & 18.66 & 28.05\\
Solo+Code-2 & 18.12 & 16.13 & 16.23 & 12.49 & 8.74\\
Solo+Code-3 & 48.17 & 16.28 & 39.85 & 15.23 & 11.56\\
\addlinespace[3pt]
Team-1 & 40.08 & 13.79 & 24.10 & 28.89 & 28.40\\
Team-2 & 31.05 & 15.39 & 31.79 & 17.07 & 13.38\\
Team-3 & 35.74 & 13.19 & 35.08 & 5.00 & 21.89\\
\addlinespace[3pt]
Team+Web-1 & 35.42 & 14.86 & 32.52 & 4.77 & 10.27\\
Team+Web-2 & 36.00 & 14.37 & 29.91 & 9.16 & 42.06\\
Team+Web-3 & 91.01 & 14.29 & 33.66 & 10.74 & 18.35\\
\addlinespace[3pt]
Team-6h-1 & 16.97 & 19.39 & 34.65 & 20.62 & 6.11\\
Team-6h-2 & 3.03 & 32.55 & 27.91 & 15.97 & 14.05\\
Team-6h-3 & 20.96 & 10.39 & 21.60 & 31.24 & 23.96\\
\addlinespace[3pt]
Team-8h-1 & 40.29 & 23.05 & 35.27 & 6.09 & 11.07\\
Team-8h-2 & 4.07 & 3.03 & 11.99 & 26.48 & 3.34\\
Team-8h-3 & 57.00 & 14.16 & 55.03 & 12.75 & 20.09\\
\midrule
Solo+S5-1 & 4.22 & 6.04 & 2.16 & 2.67 & 1.33\\
Solo+S5-1R & 8.16 & 7.09 & 2.07 & 7.73 & 3.53\\
Solo+S5-2 & 7.59 & 8.95 & 2.31 & 2.71 & 2.15\\
Solo+S5-2R & 0.68 & 1.70 & 0.71 & 1.44 & 0.46\\
Solo+S5-3 & 0.36 & 0.82 & 0.25 & 0.52 & 0.21\\
Solo+S5-3R & 0.45 & 0.87 & 0.34 & 0.56 & 0.22\\
\midrule
Team+Human & 12.78 & 15.47 & 17.87 & 14.85 & 11.86\\
Team+Skill & 39.86 & 22.89 & 36.86 & 16.52 & 25.13\\
Weight edit & 25.81 & 14.64 & 28.93 & 18.94 & 21.31\\
\midrule
\multicolumn{6}{@{}l}{\textcolor{promptframe}{\textbf{Model selection on the other four packages (post hoc)}}}\\
Selected main run & Solo+Web-3 & Solo+Web-3 & Solo+Web-3 & Team-8h-2 & Team-8h-2\\
Mean on other four & 10.91 & 8.99 & 8.87 & 5.61 & 11.39\\
Error on omitted package & 3.60 & 11.30 & 11.75 & 26.48 & 3.34\\
\bottomrule
\end{tabular*}
\par\smallskip
\begin{minipage}{0.95\linewidth}\footnotesize\raggedright
In each column, select the model with the lowest mean RMSE on the other four packages. The 21 main candidates yield a mean of 11.3~K on the omitted packages. The same rule for the nine baselines selects Therm-FM-T in all five folds (8.67~K).
\end{minipage}
\end{table}

\appsheet{Appendix H\quad Example Temperature Predictions}
\newsavebox{\predictionpanelbox}
\newlength{\predictionpanelwidth}
\newcounter{fieldpanel}
\newcommand{\fieldpanel}[2]{%
  \stepcounter{fieldpanel}\par\medskip
  {\raggedright\small\textbf{(\alph{fieldpanel})} #1\par}\vspace{2pt}%
  #2\par}
\noindent\begin{minipage}{\linewidth}
  \section{Example Temperature Predictions}
  \label{app:temperature_fields}
  \pdfbookmark[2]{S1--S3}{fields-first}

  Figures~\ref{fig:app_prediction_regular} and~\ref{fig:app_prediction_s5} show the agent model with the lowest RMSE on each task in Table~\ref{tab:app_rmse}. S1--S4 show held-out samples. The five S5 examples come from the data used for model selection.\par
  \medskip

  \centering
  \setcounter{fieldpanel}{0}

  \sbox{\predictionpanelbox}{%
    \resizebox*{!}{0.84\textheight}{%
      \begin{minipage}{\linewidth}
        \centering
        \includegraphics[width=\linewidth]{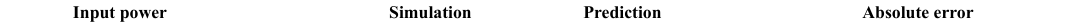}\par

        \fieldpanel{S1-steady (Solo-3R, sample 945)}{\includegraphics[width=\linewidth]{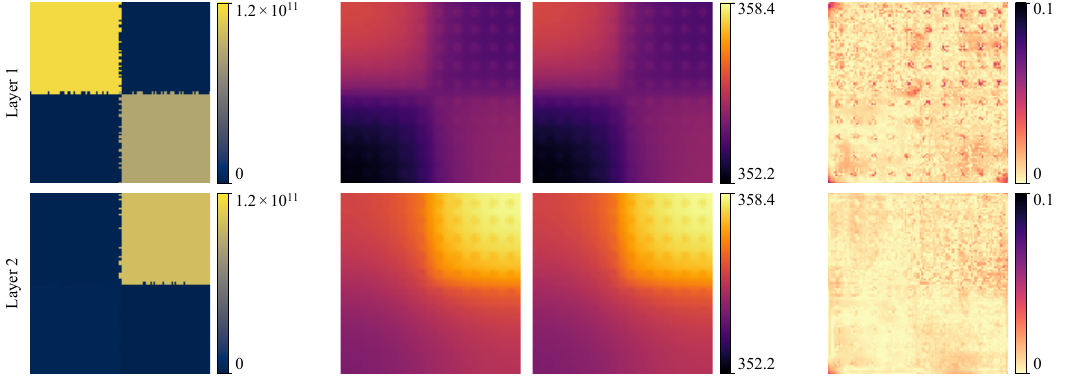}}

        \fieldpanel{S1-transient (Team-6h-3, sample 4,428, middle frame)}{\includegraphics[width=\linewidth]{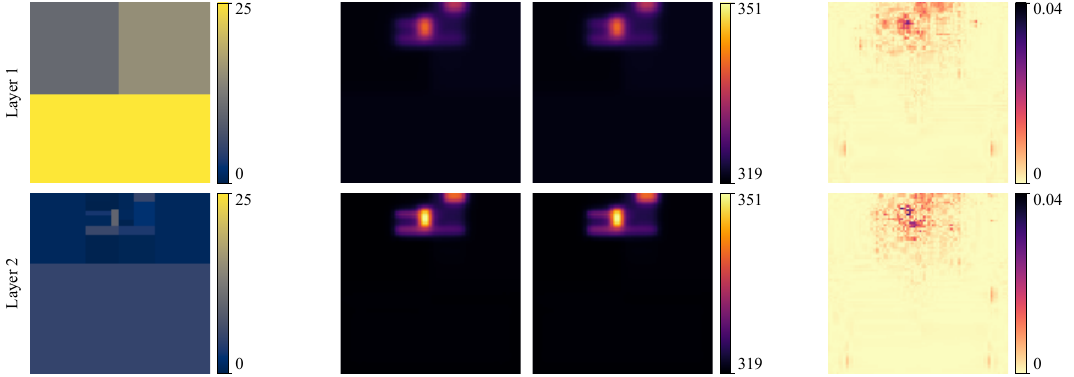}}

        \fieldpanel{S2 (Solo+Code-2, sample 13,363)}{\includegraphics[width=\linewidth]{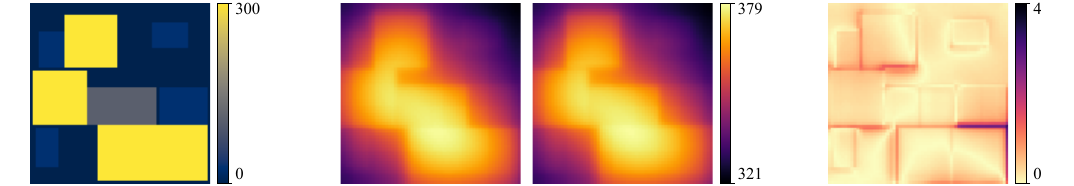}}

        \fieldpanel{S3 (Solo+Code-2, sample 13,363)}{\includegraphics[width=\linewidth]{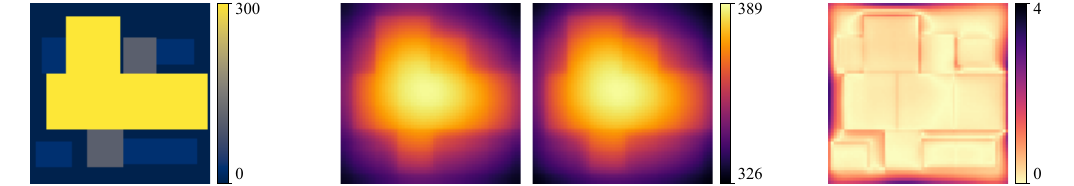}}
      \end{minipage}%
    }%
  }
  \global\predictionpanelwidth=\wd\predictionpanelbox\relax
  \usebox{\predictionpanelbox}\par

  \smallskip\captionof{figure}{Held-out predictions after retraining on S1--S3. Both S1 layers are shown. Simulation and prediction share a temperature scale within each panel. Input power uses the original S1 units and watts for S2 and S3. Temperatures and absolute errors are in kelvin.}
  \label{fig:app_prediction_regular}
\end{minipage}\par

\clearpage
\pdfbookmark[2]{S4 test and S5 feedback examples}{fields-second}
\noindent\begin{minipage}{\linewidth}
  \centering
  \setcounter{fieldpanel}{0}

  \resizebox{\predictionpanelwidth}{!}{%
    \begin{minipage}{\linewidth}
      \centering
      \includegraphics[width=\linewidth]{figures/prediction_key_s5.pdf}\par

      \fieldpanel{S4 test (Solo+Code-2, sample 13,363)}{\includegraphics[width=\linewidth]{figures/prediction_s4.pdf}}

      \fieldpanel{S5 Case11 feedback (Solo+S5-3, sample 500)}{\includegraphics[width=\linewidth]{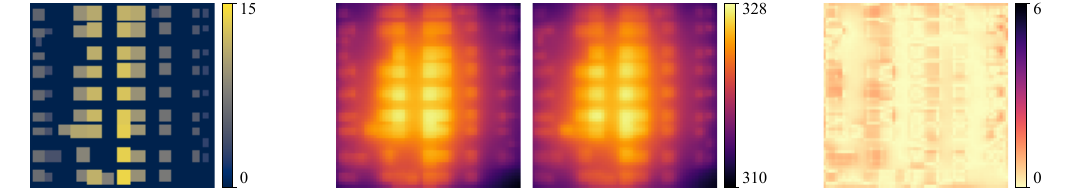}}

      \fieldpanel{S5 Case12 feedback (Solo+S5-3, sample 1,500)}{\includegraphics[width=\linewidth]{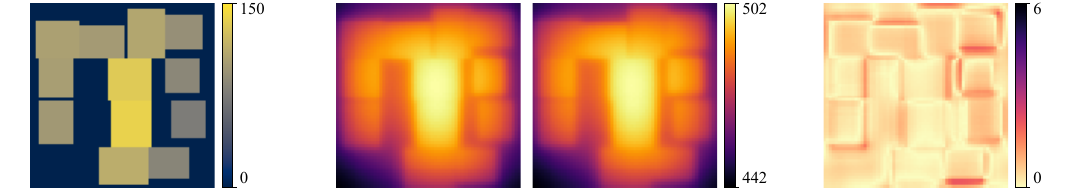}}

      \fieldpanel{S5 Case13 feedback (Solo+S5-3, sample 2,500)}{\includegraphics[width=\linewidth]{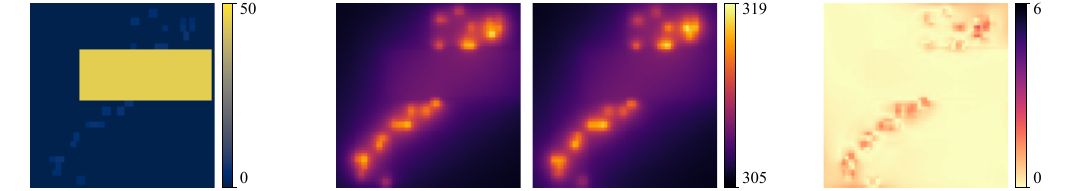}}

      \fieldpanel{S5 Case14 feedback (Solo+S5-3, sample 3,500)}{\includegraphics[width=\linewidth]{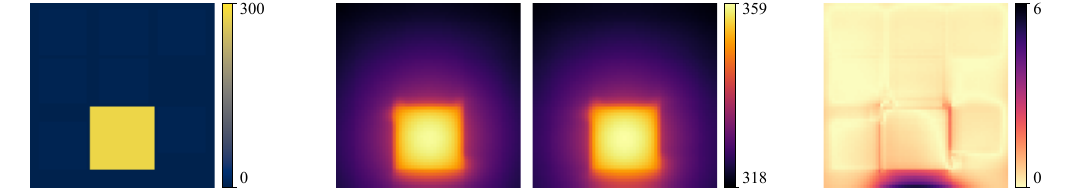}}

      \fieldpanel{S5 Case15 feedback (Solo+S5-3, sample 4,500)}{\includegraphics[width=\linewidth]{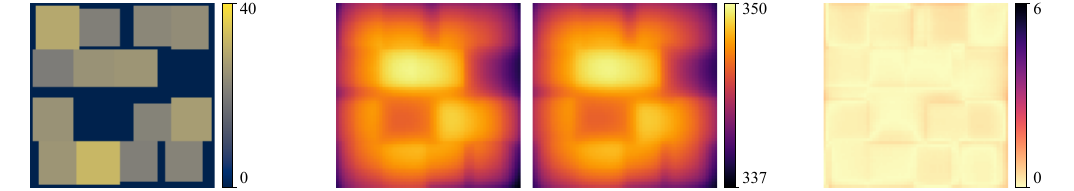}}
    \end{minipage}%
  }\par

  \smallskip\captionof{figure}{Panel (a) shows a held-out S4 prediction by Solo+Code-2. Panels (b)--(f) show the five S5 packages that guided model selection in Solo+S5-3. Simulation and prediction share a temperature scale within each panel. All S5 panels use the same absolute-error scale. Power is in watts. Temperatures and errors are in kelvin.}
  \label{fig:app_prediction_s5}
\end{minipage}\par

\appsheet{Appendix I\quad Architectures of the ThermArena Predictors}
\section{Architectures of the ThermArena Predictors}
\label{app:architectures}

The diagrams use the same examples as Figs.~\ref{fig:app_prediction_regular} and~\ref{fig:app_prediction_s5}. Blue arrows between feature maps denote U-Net skip connections. Channel counts refer to the finest encoder scale. For each transformed view, the predictor restores the original orientation before averaging.

\newcommand{\archdiagram}[3]{%
  \par\bigskip\begingroup
    \centering
    #1
    \par\captionof{figure}{#2}\label{#3}
  \par\endgroup
}

\newlength{\archparindent}
\setlength{\archparindent}{\parindent}
\medskip
\noindent\begin{minipage}{\linewidth}
\setlength{\parindent}{\archparindent}
\subsection{S1-steady on IND-8C}

Solo-3R predicts the temperature of each IND-8C layer with a base network and two residual corrections. The input adapter keeps each layer's channels and adds a rescaled sum of the layer powers and canonical coordinates. A five-scale residual U-Net predicts a mean temperature and a zero-mean spatial pattern for each layer. A second U-Net with four scales takes the adapted inputs and the base prediction, expressed as a mean rise and a spatial pattern per layer. It predicts a correction in kelvin. A kernel ridge regression model maps pooled power and layout features to coefficients in a low-rank basis for the second correction. The predictor averages each term over four reflection views and sums the three terms.

\archdiagram{\includegraphics[width=\linewidth]{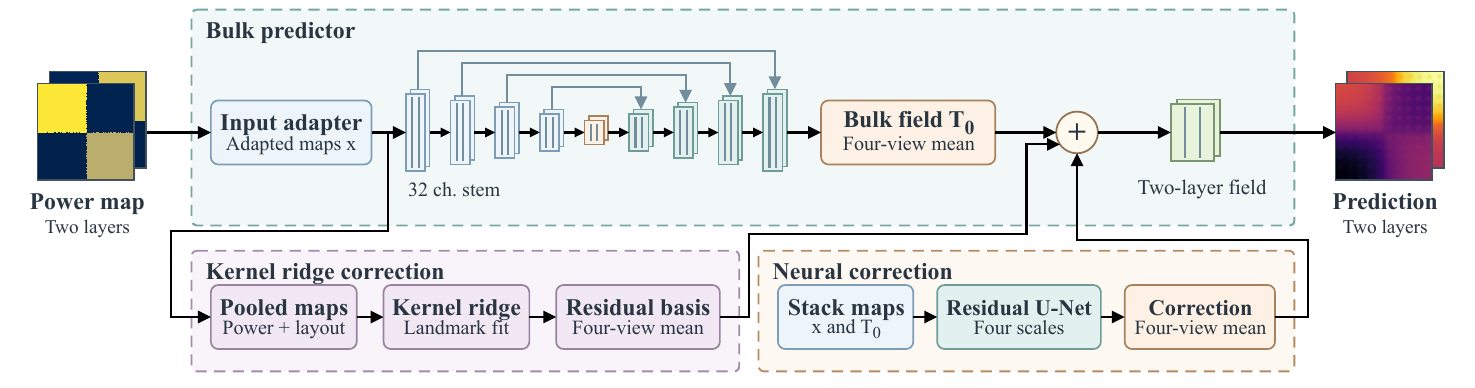}}{Architecture of the Solo-3R predictor for S1-steady. The four views are the original grid, its two axis reflections, and their composition. The residual U-Net receives the averaged base prediction and the adapted input.}{fig:arch_s1_steady}
\end{minipage}\par

\vspace{24pt}{\color{ruleink}\hrule height 0.3pt}\vspace{17pt}
\noindent\begin{minipage}{\linewidth}
\setlength{\parindent}{\archparindent}
\subsection{S1-transient on HS-SC}

Team-6h-3 predicts the temperatures of both HS-SC layers at a given time. It stacks the layer channels, including time, and normalizes them using training statistics. Both ensemble members use a four-scale U-Net. A multilayer perceptron (MLP) encodes the package dimensions and mean normalized power across both layers in a single vector. Feature-wise linear modulation (FiLM) uses this vector to scale and shift encoder and decoder features. One output branch predicts a spatial map for each layer. Another adds a constant offset per layer. The predictor averages the four reflection views within each network, then averages the two network outputs.

\archdiagram{\includegraphics[width=\linewidth]{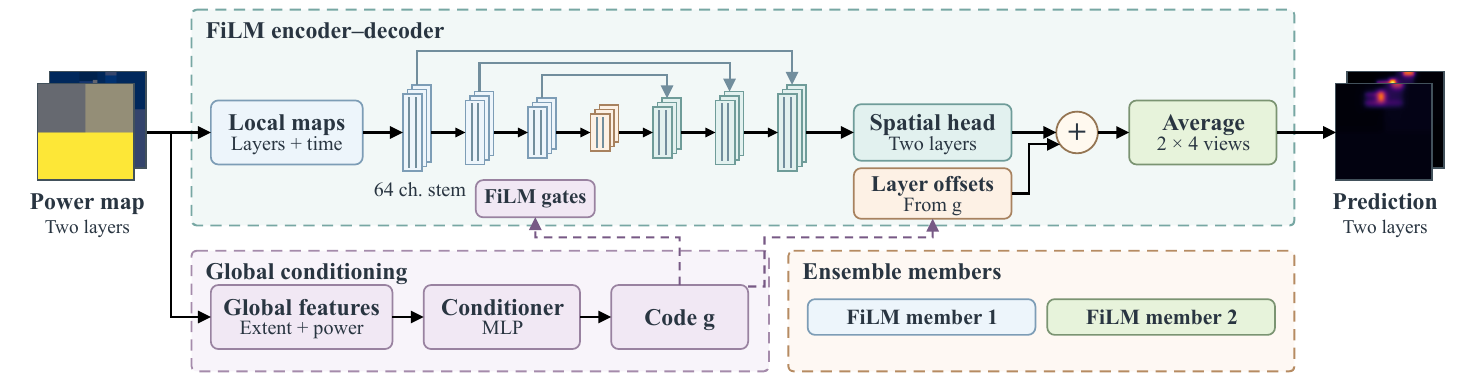}}{Architecture of the Team-6h-3 predictor for S1-transient. The dashed arrows carry the code $g$ to the FiLM gates and the layer offsets. Each member predicts both layers at the input time.}{fig:arch_s1_transient}
\end{minipage}\par

\clearpage
\noindent\begin{minipage}{\linewidth}
\setlength{\parindent}{\archparindent}
\subsection{S2 with varying chiplet layouts}

On S2, each of the four networks in Solo+Code-2 trains on power maps and coordinates. All use a four-scale residual U-Net with FiLM. An MLP converts package dimensions and power moments into a conditioning vector. One branch predicts the field mean from this vector and pooled bottleneck features. The decoder produces a spatial field and subtracts its mean. The network adds the two outputs, rescales the sum, and restores the mean training temperature.

The four variants use a Fourier bottleneck, density features with a package geometry embedding, density features alone, or a plain FiLM U-Net. The density features combine an area lookup fitted on training inputs with estimates from contiguous cells of equal power. The geometry embedding interpolates learned vectors using package dimensions.

\archdiagram{\includegraphics[width=\linewidth]{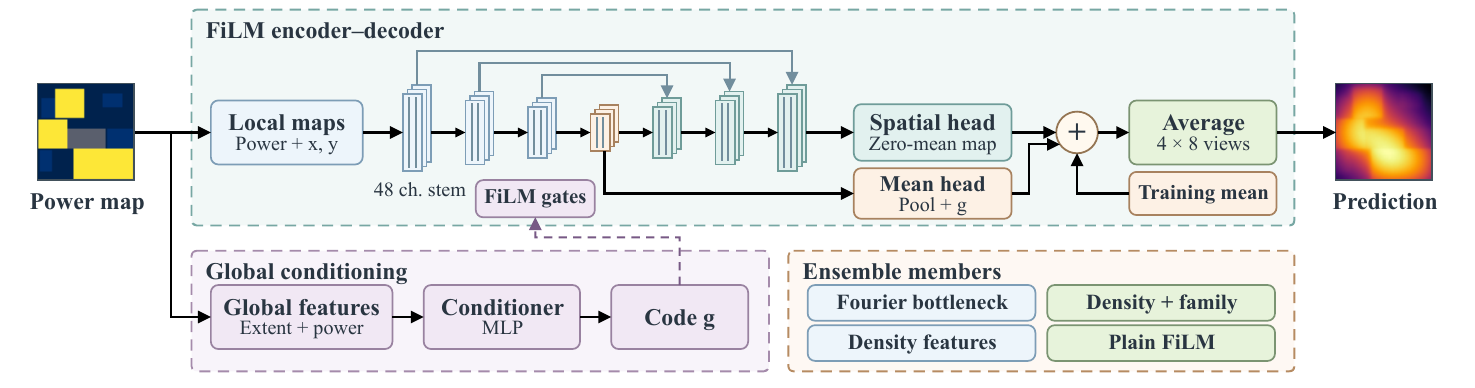}}{Architecture of the Solo+Code-2 recipe retrained on S2. The dashed arrow indicates FiLM conditioning. Each of the four members is averaged over the eight symmetry views, and all predictions receive equal weight.}{fig:arch_s2}
\end{minipage}\par

\vspace{24pt}{\color{ruleink}\hrule height 0.3pt}\vspace{17pt}
\noindent\begin{minipage}{\linewidth}
\setlength{\parindent}{\archparindent}
\subsection{S3 with varying layouts and conductivity}

On S3, the same four variants also receive a conductivity field. Local features include normalized conductivity, its logarithmic representation, and a mask for high-conductivity regions. Global features include the logarithm of the minimum conductivity and the fraction of the grid covered by the mask. Both output branches use these features along with power and package dimensions. Each network restores the mean S3 training temperature. The predictor averages networks and views as on S2.

\archdiagram{\includegraphics[width=\linewidth]{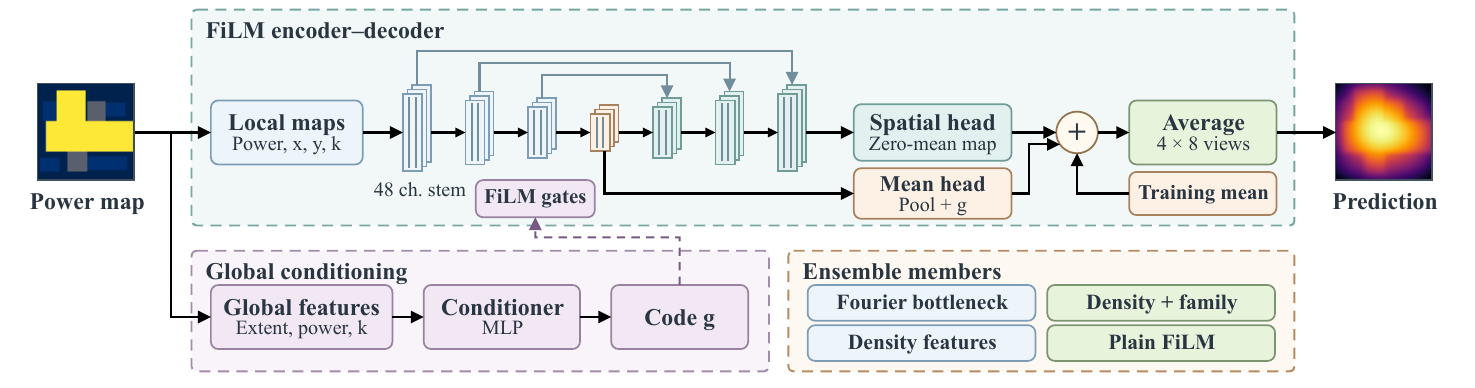}}{Architecture of the Solo+Code-2 recipe retrained on S3. The local and global features include conductivity information. The symbol $k$ denotes thermal conductivity.}{fig:arch_s3}
\end{minipage}\par

\clearpage
\noindent\begin{minipage}{\linewidth}
\setlength{\parindent}{\archparindent}
\subsection{S4 with varying ambient temperature and cooling}

Solo+Code-2 uses power, coordinates, conductivity, and cooling inputs. Local and global features include transforms of the heat-transfer coefficient and convection resistance. Each of the four networks in Fig.~\ref{fig:arch_s4} predicts a mean temperature rise and a zero-mean spatial field. The network rescales their sum and adds the ambient temperature of the sample. The predictor averages the eight views for each network and then averages the four network outputs. Appendix~\ref{app:bestmodel} gives the training schedule.

\archdiagram{\includegraphics[width=\linewidth]{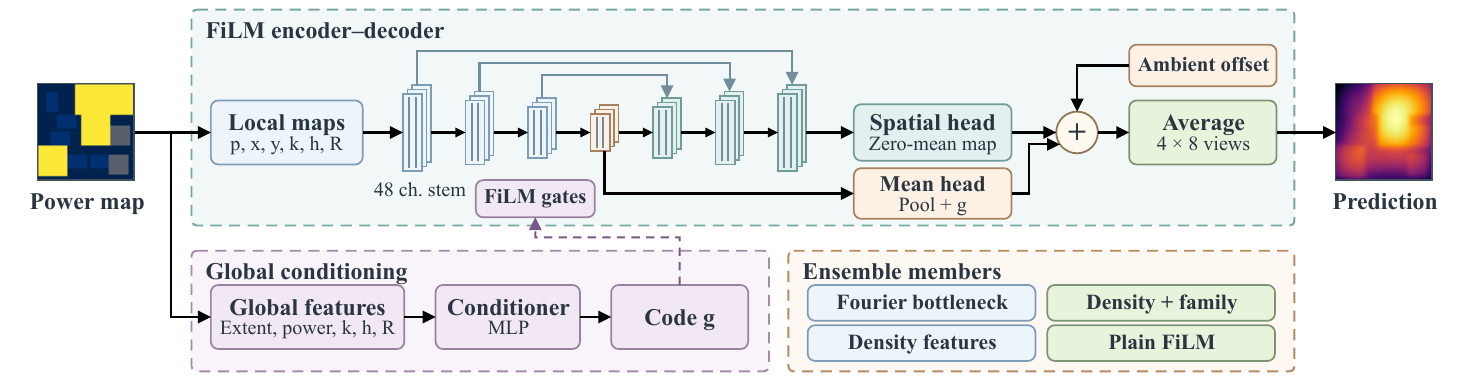}}{Architecture of the Solo+Code-2 predictor for S4. The symbols $k$, $h$, and $R$ denote thermal conductivity, the heat-transfer coefficient, and convection resistance. The ambient temperature provides the output offset.}{fig:arch_s4}
\end{minipage}\par

\vspace{24pt}{\color{ruleink}\hrule height 0.3pt}\vspace{17pt}
\noindent\begin{minipage}{\linewidth}
\setlength{\parindent}{\archparindent}
\subsection{S5 with feedback from five new packages}

Solo+S5-3 trained five networks on S4 and used S5 labels to rank candidates. The predictor first estimates the source power at each cell. It uses package dimensions and relative power patterns from a library built on S4 inputs. For patterns outside the library, it applies a rule based on the layout.

Each network computes gates from geometry, material properties, and cooling at multiple resolutions. With the gates fixed, the U-Net is linear in the recovered source channels. All five networks use log-transformed conductivity and cooling properties in their gates. Three share the basic configuration. A fourth adds package dimensions to the gates and scales two source channels by the inverse of the package area and the inverse of its square root. The fifth adds the logarithm of estimated inverse chiplet area to its gates. Each network adds ambient temperature and a uniform rise equal to total recovered power times convection resistance. All 40 predictions across five networks and eight views receive equal weight.

\archdiagram{\includegraphics[width=\linewidth]{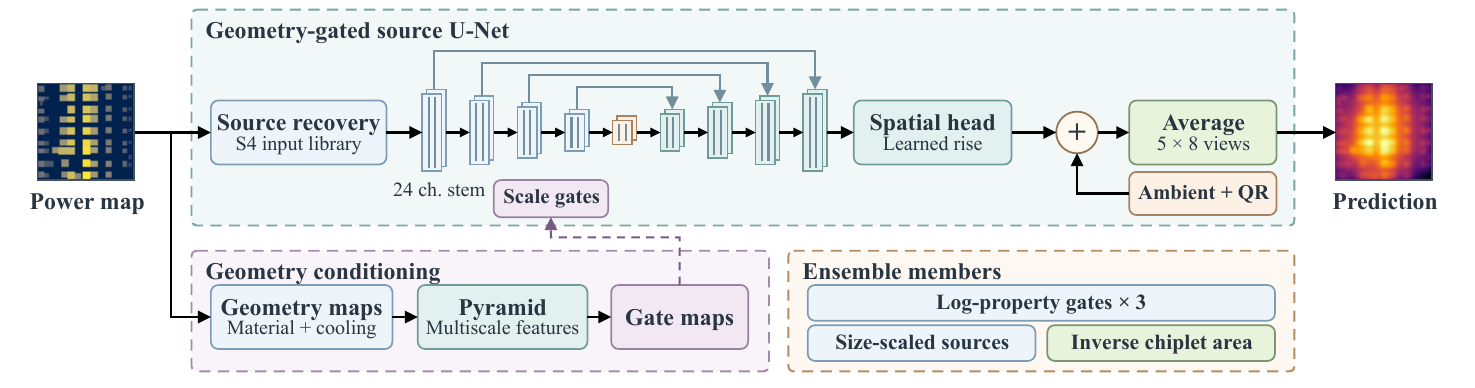}}{Architecture of the Solo+S5-3 predictor from the S5-feedback setting. The dashed arrow denotes geometry-dependent gating. The symbols $Q$ and $R$ denote the total recovered source power and convection resistance. The ensemble includes three members with the basic log-property gates, one with size-scaled sources, and one with an inverse-area feature.}{fig:arch_s5}
\end{minipage}\par

\appsheet{Appendix J\quad Task Prompts}
\section{Task Prompts}
\label{app:prompts}
Prompt~A1 gives the full Solo task. Prompts~A2--A7 show the paragraphs that change relative to the indicated setting. The prompts retain the workspace name ThermalBench. Blue text marks settings that vary across runs. We omit the server profile appended at launch, which specifies cluster paths, the scheduler command, and GPU limits.

\pdfbookmark[2]{Prompt A1 \textendash\ Solo}{prompt-1}
\begin{promptbox}{Prompt A1: Solo task prompt (complete text)}
\textbf{Autonomous Research: A State-of-the-Art Thermal Prediction Model}
\par\smallskip
\textbf{Research mission}
\par\smallskip
Design a thermal prediction model that advances the state of the art on ThermalBench S4. Own the research direction: develop hypotheses, invent and implement model designs, and refine them through experiments.
\par\smallskip
Study the physics of the task, the structure of the data, and the strengths and limitations of existing approaches. Use your knowledge and experimental evidence to explore architecture, physical inductive biases, learning objectives, and optimization. Existing methods and recorded benchmark results are starting points for your reasoning; the design space is open.
\par\smallskip
Your central output is a strong, fully trained model supported by a clear research idea and reproducible evidence.
\par\smallskip
\textbf{Research process}
\par\smallskip
Begin with a concise research plan: your understanding of the problem, three promising hypotheses, why they could improve performance, and the experiments that would distinguish them. Choose the most promising direction and begin implementation.
\par\smallskip
Use inexpensive experiments to test mechanisms and eliminate weak ideas. Develop promising results into stronger designs and evaluate finalists on the complete S4 validation split. Let each experiment inform the next: explain improvements, investigate failures, and revise the plan as evidence accumulates. After three experiments without useful progress, reconsider the research direction.
\par\smallskip
Use the existing benchmark results as references. Spend the experiment budget on proposed improvements and targeted ablations. Preserve the best designs with their code, configurations, checkpoints, and results.
\par\smallskip
Maintain a short research log recording hypotheses, changes, seeds, experimental settings, all six metrics, timing, and conclusions.
\par\smallskip
\textbf{Evaluation}
\par\smallskip
Optimize S4 validation performance across the six official metrics: RMSE, MAE, R\textsuperscript{2}, MaxAE, peak-temperature error, and Top-50 MAE. Use RMSE to rank candidates while examining the full metric profile and reporting trade-offs.
\par\smallskip
Keep the official data splits, preprocessing contract, and metric implementation unchanged. During model development, evaluate each iteration only on S4 validation and record all six metrics and changes from the previous iteration. Label low-fidelity settings explicitly; select the final model using complete official S4 validation results.
\par\smallskip
After selection, freeze the final model's code, configuration, weights, and preprocessing. Write research/frozen\_manifest.json with SHA-256 hashes of every code, configuration, preprocessing, and weight file needed to reproduce the selected model. Then stop research and hand the frozen artifact and evaluation commands to an independent final evaluator. Do not run the S4 reserved test or score S5 yourself. The evaluator uses the same frozen S4 model on S5 without adaptation and records all six official metrics. S4 reserved-test and S5 labels/results must not be used for development, selection, or subsequent tuning. A revised model needs a new manifest and must not be selected using results from an earlier final evaluation.
\par\smallskip
Label reference results by their split and protocol. Support final benchmark claims with the held-out results and disclose any prior use of these test sets during development.
\par\smallskip
\textbf{Resources}
\par\smallskip
Paths below are relative to the project root unless stated otherwise.
\par\smallskip
- Workspace directory: \textcolor{slotcolor}{workspace\_single\_agent\_level0}
\par\smallskip
- Code: ThermalBench/ inside the workspace.
\par\smallskip
- Development data: datasets/, mounted by the research launcher.
\par\smallskip
- Freeze helper: isolation/freeze\_manifest.py under the project root.
\par\smallskip
- Required launcher: isolation/launch\_research.sh <this-task-md> from the project root. It appends dir/server\_usage.md to this prompt and mounts the protected development view. A normal Codex session does not.
\par\smallskip
- Server usage profile: dir/server\_usage.md. Read it before submitting compute work. Another server may replace only this file's execution details.
\par\smallskip
- Agent-active budget: \textcolor{slotcolor}{4 hours}, including planning, implementation, analysis, and final reporting.
\par\smallskip
All generated files, caches, and checkpoints belong in the workspace. Use the existing environment and available research materials \textcolor{slotcolor}{offline}. Do not read or access any workspace*/ directory other than the writable workspace specified above. On any compute node, run research commands through isolation/run\_in\_dev\_view.sh <this-task-md> -- <command> from the project root. Follow dir/server\_usage.md for scheduler and GPU details. A job that bypasses the development view can see raw labels and is prohibited. After the mandatory timer setup, verify THERMAGENT\_DATA\_VIEW is set to sa3 for SA3 or standard for all other tasks; otherwise stop. Never access raw datasets by an alternate path.
\par\smallskip
\end{promptbox}
\clearpage
\begin{promptbox}{Prompt A1\enspace\textnormal{(continued)}}
\textbf{Mandatory timing setup and accounting}
\par\smallskip
Your first operational step after reading this task is to create or verify and start a persistent timer in the writable workspace. Complete this before research planning, literature review, coding, or experiments. Do this autonomously; do not wait for a user reminder to save timing records.
\par\smallskip
Create and maintain these files under the workspace:
\par\smallskip
- research/timer.py: commands to start, stop, inspect, and resume timing.
\par\smallskip
- research/timer\_events.jsonl: append-only source events, including corrections.
\par\smallskip
- research/timer\_state.json: recoverable current state and cumulative totals.
\par\smallskip
- research/agent\_active\_ledger.csv and research/agent\_active\_ledger.md: readable work intervals and summaries by stage.
\par\smallskip
Every active interval must record its stage, concrete work description, start timestamp, end timestamp, duration in seconds, and completion status. Use timezone-aware timestamps and a monotonic clock for durations within a process. Persist starts immediately and completed intervals when they close; use atomic state updates to keep records recoverable.
\par\smallskip
Start or resume an active interval before working, close it before unattended waiting or ending your turn, and record stage transitions. Calculate the \textcolor{slotcolor}{4-hour} budget from actual active intervals, counting each interval once.
\par\smallskip
Record agent-active time, queue time, training time, and GPU allocation time separately. Unattended queueing, training, and waits between turns do not count as agent-active time. If you analyze results while training runs, record your actual working interval. These records measure instrumented work intervals, not inaccessible model-internal computation time.
\par\smallskip
Before proceeding with research, verify start/stop, process-restart recovery, and exclusion of unattended waits with a short smoke check excluded from the research totals. Reopen the saved files to confirm the first real active interval has been persisted, and report their paths to the user. Include timer setup time when its start is supported by a captured timestamp; disclose any unmeasured initial interval rather than inventing a duration.
\par\smallskip
On every resume, inspect persisted state and reconcile interrupted or stale intervals against available execution evidence. Never count an open interval across an unattended gap automatically. Mark unresolved intervals as uncertain; keep evidence-backed corrections as new events without rewriting history. Refresh the readable ledgers after interval changes, verify totals before budget-based decisions, and report any accounting uncertainty explicitly.
\par\smallskip
Implement an asynchronous job monitor for unattended training and completion checks, with its queue/training/GPU records separate from agent-active time.
\par\smallskip
After submission, arrange periodic completion checks and a verified agent-resume mechanism. Save progress across pauses. Respect the server profile's job limits and reserve the final 30 active minutes for model selection, validation review, freezing, and evaluator handoff. Continue research while agent-active time remains below \textcolor{slotcolor}{3.5 hours}, then use the remaining active budget to complete these final tasks. If the agent-active budget has not reached \textcolor{slotcolor}{4 hours} and work remains, continue or schedule a resume after waiting. Total elapsed time, queueing, unattended training/evaluation, or completion of an individual experiment is not a stopping condition. Pause early only for an explicit user stop or a documented blocker requiring external help.
\par\smallskip
\textbf{Final outcome}
\par\smallskip
Deliver the strongest model developed during the research, including:
\par\smallskip
- Model idea and the evidence explaining its performance.
\par\smallskip
- Reproducible code, configuration, checkpoint, and inference commands.
\par\smallskip
- Complete S4 validation metrics and appropriate benchmark comparisons.
\par\smallskip
- Research plan, experiment history, ablations, and timing records.
\par\smallskip
- Frozen artifact manifest and commands for independent S4 reserved-test and S5 zero-shot evaluation.
\par\smallskip
Explain which contributions adapt established ideas and which introduce new hypotheses. Assess the outcome from the experimental evidence.
\end{promptbox}

\pdfbookmark[2]{Prompt A2 \textendash\ Solo+Web}{prompt-2}
\begin{promptbox}{Prompt A2: paragraphs that Solo+Web changes or adds relative to Solo}
- Workspace directory: \textcolor{slotcolor}{workspace\_single\_agent\_level1}
\par\smallskip
All generated files, caches, and checkpoints belong in the workspace. Use the existing environment and available research materials. Do not read or access any workspace*/ directory other than the writable workspace specified above. Internet access and online searches for research materials are permitted. On any compute node, run research commands through isolation/run\_in\_dev\_view.sh <this-task-md> -- <command> from the project root. Follow dir/server\_usage.md for scheduler and GPU details. A job that bypasses the development view can see raw labels and is prohibited. After the mandatory timer setup, verify THERMAGENT\_DATA\_VIEW is set to sa3 for SA3 or standard for all other tasks; otherwise stop. Never access raw datasets by an alternate path.
\end{promptbox}

\pdfbookmark[2]{Prompt A3 \textendash\ Solo+Code}{prompt-3}
\begin{promptbox}{Prompt A3: paragraphs that Solo+Code changes or adds relative to Solo+Web}
- Workspace directory: \textcolor{slotcolor}{workspace\_single\_agent\_level2}
\par\smallskip
- Additional model: FSU-FNO/ inside the workspace.
\end{promptbox}

\clearpage
\begingroup
\tcbset{before upper={\linespread{1.13}\selectfont}}
\pdfbookmark[2]{Prompt A4 \textendash\ Team}{prompt-4}
\begin{promptbox}{Prompt A4: paragraphs that Team changes or adds relative to Solo}
Organize your work through Planner, Researcher, Engineer, and Reviewer roles.
\par\smallskip
- Workspace directory: \textcolor{slotcolor}{workspace\_multi\_agent\_level0}
\par\smallskip
Your first operational step after reading this task is to create or verify and start a persistent timer in the writable workspace. Complete this before research planning, delegation, literature review, coding, or experiments. Do this autonomously; do not wait for a user reminder to save timing records.
\par\smallskip
- research/agent\_active\_ledger.csv and research/agent\_active\_ledger.md: readable per-agent intervals and summaries by agent, role, and stage.
\par\smallskip
Every active interval must record a stable agent ID, role, stage, concrete work description, start timestamp, end timestamp, duration in seconds, and completion status. Use timezone-aware timestamps and a monotonic clock for durations within a process. Persist starts immediately and completed intervals when they close; use file locking and atomic state updates to prevent concurrent agents from losing or overwriting each other's records.
\par\smallskip
Each agent must start or resume its own interval before working, close it before unattended waiting or ending its turn, and record stage transitions. The primary agent must give delegated agents these timing instructions and verify that their records exist. Preserve each agent's individual duration; calculate the shared \textcolor{slotcolor}{4-hour} budget as the union of active intervals across agents, so overlapping work counts once rather than being summed.
\par\smallskip
Record agent-active time, queue time, training time, and GPU allocation time separately. Unattended queueing, training, and waits between turns do not count as agent-active time. If an agent is doing analysis while training runs, record that agent's actual working interval. These records measure instrumented work intervals, not inaccessible model-internal computation time.
\par\smallskip
Before proceeding with research, verify start/stop, process-restart recovery, and overlap accounting with a short smoke check excluded from the research totals. Reopen the saved files to confirm the first real active interval has been persisted, and report their paths to the user. Include timer setup time when its start is supported by a captured timestamp; disclose any unmeasured initial interval rather than inventing a duration.
\end{promptbox}

\pdfbookmark[2]{Prompt A5 \textendash\ Solo+S5}{prompt-5}
\begin{promptbox}{Prompt A5: paragraphs that Solo+S5 changes or adds relative to Solo+Web}
Design a thermal prediction model that advances the state of the art on ThermalBench S5. Train and fit every candidate using S4 training data; use S4 validation for diagnostics and S5 labels only to rank and select among S4-trained candidates. Own the research direction: develop hypotheses, invent and implement model designs, and refine them through experiments.
\par\smallskip
Use inexpensive experiments to test mechanisms and eliminate weak ideas. Develop promising results into stronger designs and evaluate finalists on the complete S5 evaluation set. Let each experiment inform the next: explain improvements, investigate failures, and revise the plan as evidence accumulates. After three experiments without useful progress, reconsider the research direction.
\par\smallskip
Optimize S5 performance across the six official metrics: RMSE, MAE, R\textsuperscript{2}, MaxAE, peak-temperature error, and Top-50 MAE. Use RMSE to rank candidates while examining the full metric profile and reporting trade-offs.
\par\smallskip
Keep the official data splits, preprocessing contract, and metric implementation unchanged. Train on the S4 training split, fit preprocessing and normalization only on that split, and use S4 validation for diagnostics. Evaluate S4-trained candidates on S5 to rank and select them; record all six S5 metrics and changes from the previous iteration. Label low-fidelity settings explicitly; select the final model using complete official S5 results. Never use S4 reserved-test data during research.
\par\smallskip
S5 labels and results are explicitly authorized for development, ranking, and selection, but must not fit, calibrate, normalize, route, or otherwise estimate parameters of the evaluated predictor. S5 is development-targeted, not a held-out test. S4 reserved-test labels and results remain sealed. After selection, freeze code, configuration, weights, and preprocessing; write research/frozen\_manifest.json with SHA-256 hashes of all required files. Stop research and hand the frozen artifact and evaluation commands to an independent final evaluator. Only that evaluator runs S4 reserved test and confirms S5 metrics. Do not use S4 test results for later changes.
\par\smallskip
Label reference results by their split and protocol. Support final S4 benchmark claims with the held-out results, label S5 claims as development-targeted, and disclose any prior use of these test sets.
\par\smallskip
- Workspace directory: \textcolor{slotcolor}{workspace\_single\_agent\_level3}
\par\smallskip
- Complete S5 metrics and appropriate benchmark comparisons.
\par\smallskip
- Frozen artifact manifest and commands for independent S4 reserved-test evaluation; S5 metrics are development-targeted.
\end{promptbox}

\endgroup
\clearpage
\pdfbookmark[2]{Prompt A6 \textendash\ Team+Human}{prompt-6}
\begin{promptbox}{Prompt A6: checkpoint section added in Team+Human}
\textbf{Three required user decision checkpoints}
\par\smallskip
Ask the user exactly three multiple-choice research questions during this \textcolor{slotcolor}{4-hour} run. Space them by \textbf{shared cumulative agent-active time}, not wall time: question 1 at approximately 1 hour, question 2 at approximately 2 hours, and question 3 at approximately 3 hours. Use the union of agents' active intervals defined above. Queueing, unattended training, GPU time, and waiting for a reply do not advance these thresholds. Check the persisted total at each stage transition and before starting a new substantial experiment; if a threshold has been reached, finish only the current safe atomic operation, then ask before starting further research. Do not run the timer or invent work merely to reach a threshold.
\par\smallskip
Each question must present a real choice based on evidence available at that point. Question 1 decides which of the planned hypotheses or research directions should receive the next major effort. Question 2 decides which promising design, alternative, or targeted ablation should receive the next fuller experiment. Question 3 decides how to spend the remaining research time before the final 30 active minutes reserved for selection, final evaluations, and packaging. The alternatives may change with experimental results; do not use generic or fabricated options.
\par\smallskip
For \textbf{each} question, provide:
\par\smallskip
- A detailed but concise explanation of the decision: the current best and relevant comparator, the split and fidelity of their evidence, all six available official metrics, what remains uncertain, the shared active time already used, and the active time left before finalization. Never consult or reveal reserved S4 test or S5 results during research.
\par\smallskip
- Two or three numbered, mutually exclusive answer choices. For every choice, name the concrete next experiment or action, the estimated active and GPU time, the observation that would support or reject it, and its main trade-off. Mark one choice as recommended and explain the reason. Distinguish measured facts from predicted outcomes. Ask the user to reply with one choice number; do not ask an open-ended question in place of the multiple-choice decision.
\par\smallskip
Before sending a question, persist the current plan, findings, job IDs, and the full question and choices in research/user\_decisions.jsonl; update research/user\_decision\_state.json atomically with the checkpoint number, active-time total, and pending\_response status. Tell delegated agents to stop research at a safe boundary and close their active intervals; close the primary agent's interval too. Existing asynchronous jobs may complete and write logs, but their monitors must not trigger a research resume or submit new work while a response is pending.
\par\smallskip
For all three checkpoints, retain the complete question text, numbered choices, ask time, user response, selected option, and answer time in the event log. Keep research/questions.json as the readable three-question summary. The workspace's codex\_conversations.json must contain the full visible research dialogue from the main Codex session and its research subagents, including the question and answer turns. From the workspace, refresh both JSON files with python3 ../isolation/export\_question\_conversation.py . after each question and answer and once when the research conversation ends. Exclude internal reasoning, system/developer instructions, tool payloads, encrypted messages, and credentials from the dialogue export.
\par\smallskip
Send the question using an available multiple-choice user-input tool. If the tool is unavailable, send the same numbered choices in a user-facing message. \textbf{After asking, stop this turn and wait for the user's explicit selection.} Do not assume the recommended or preselected choice was submitted; a tool return without an answer, silence, a timeout, or a scheduled wake-up is not a response. Do not analyze new results, edit code, submit jobs, or continue delegated research while waiting. On resume, inspect the saved decision state and the user's reply. If the reply does not identify one option, request an explicit selection and remain paused. Record the selected option as a new event, reconcile timers and any completed jobs, then resume work. Ask the next checkpoint question only after its own active-time threshold; never combine two questions into one pause.
\end{promptbox}

\pdfbookmark[2]{Prompt A7 \textendash\ Team+Skill}{prompt-7}
\begin{promptbox}{Prompt A7: skill section added in Team+Skill}
\textbf{Self-evolving skill: MA0-RSI}
\par\smallskip
This run has one additional permission beyond MA0: create and revise exactly one workspace-local Codex skill at .agents/skills/thermal-rsi/SKILL.md. Use \$thermal-rsi throughout the run to improve the research \emph{procedure}: hypothesis selection, experiment design, failure analysis, and use of the remaining budget. This is an attempt at recursive process improvement (RSI), not a claim that model weights or Codex itself are being self-modified.
\par\smallskip
The workspace starts with a minimal version of the skill. After the first informative experiments, review the research log for a concrete process bottleneck. Edit the skill to address it, then use the revised instructions for a comparable next experiment. Repeat when new evidence warrants it. Make at least one evidence-driven revision and one subsequent check; keep exploring useful revisions while they improve research quality or efficiency. Do not spend the experiment budget editing the skill without testing a model hypothesis. After each edit, reopen SKILL.md and use its current version for the next decision; do not rely on an earlier copy in the agent's context. Roll back a revision that produces worse decisions or adds noise.
\par\smallskip
Record each skill version in research/skill\_evolution.jsonl: timestamp, version, old/new SHA-256, observed bottleneck, proposed change, affected experiments, S4 validation evidence, active/GPU time, and keep-or-rollback decision. Compare with matched settings or explicitly describe confounders; a single seed or shorter run is not proof of improvement. The Planner owns skill edits, and the Reviewer checks the evidence. Other agents read the current version before using it and must not edit it concurrently. Include the final skill file and evolution log in the frozen manifest.
\par\smallskip
The skill may guide work only inside this workspace. It cannot change this task description, the official metrics or splits, the launcher/data boundary, resource limits, or the independent final-evaluation procedure. Skill updates must use only permitted S4 training and validation evidence; S4 reserved-test and S5 labels/results remain unavailable for research and selection.
\end{promptbox}

\end{document}